%% file: eacl_2027_findings_arxiv.tex
\documentclass[11pt]{article}

\usepackage[preprint]{acl}

\usepackage{times}
\usepackage{latexsym}

\usepackage[T1]{fontenc}

\usepackage[utf8]{inputenc}

\usepackage{microtype}

\usepackage{inconsolata}

\usepackage{graphicx,xcolor}
\usepackage{microtype}
\usepackage{hyperref}
\usepackage{url}
\usepackage{booktabs}
\usepackage{array}
\usepackage{spverbatim}
\usepackage{multirow}

\usepackage{colortbl} %
\usepackage{pifont}   %

\usepackage{lineno}
\usepackage{amsmath}

\definecolor{darkblue}{rgb}{0, 0, 0.5}
\hypersetup{colorlinks=true, citecolor=darkblue, linkcolor=darkblue, urlcolor=darkblue}

\definecolor{darkred}{RGB}{230, 0, 0}
\definecolor{darkgreen}{RGB}{0, 178, 0}

\definecolor{movecolor}{RGB}{0,112,192}

\usepackage{tcolorbox}
\tcbuselibrary{breakable}
\newtcolorbox{promptbox}[1][]{
  breakable, colback=gray!5, colframe=gray!60, boxrule=0.5pt, arc=1mm,
  left=1.5mm, right=1.5mm, top=1mm, bottom=1mm,
  fontupper=\small, fonttitle=\small\bfseries, title={#1}
}
\newcommand{\promptspace}[1]{\hspace*{#1\fontdimen2\font}}

\title{UI-Redline-bench: A Benchmark for Web UI Code Modification based on Redline Instructions}

\author{
 Satoshi Hiai, 
 Ryo Fujii, 
 Yosuke Kishinami, 
 Makoto Morishita
\\
 Future Corporation
\\
 \texttt{team-nlp-research@future.co.jp}
}

\begin{document}
\maketitle
\begin{abstract}
While humans frequently use non-linguistic visual marks such as simple sketches in collaborative work, interpreting these marks remains a crucial challenge for Vision-Language Models (VLMs).
To systematically evaluate this capability, we focus on the Web UI development ``redline'' process as a practical scenario where such intuitive marks are essential for conveying intent that is difficult to verbalize.
Accordingly, we propose a novel code modification task driven by visual instructions on screenshots and introduce a new benchmark \textbf{UI-Redline-bench}.
Unlike existing benchmarks that primarily rely on natural language instructions, our benchmark uniquely challenges models to process human-crafted visual annotations directly as input, closely mirroring real-world design review practices.
Evaluation experiments using major VLMs reveal that current models still face significant hurdles in appropriately interpreting these visual marks.
In particular, our analysis suggests that integrating spatially distant information, such as resolving references connected by annotated arrows, is a key difficulty.
\end{abstract}

\input{figures/fig_overview}
\section{Introduction}
\label{sec:introduction}
Non-linguistic marks, such as simple sketches, often serve as a practical means in human collaborative work to convey nuanced intent that is difficult to express precisely through language~\citep{Tversky:TopiCS2011:visualizing,Chandrasegaran:DIS2018:sketching}.
As such, it is equally essential for Vision-Language Models (VLMs) to understand various non-linguistic marks to facilitate effective human-AI collaboration.
However, most existing benchmarks solely focus on natural language instructions~\citep{Dai:NeurIPS2023:instructblip,Huang:IJCV2025:visual-instruction,Fu:NeurIPS2025:mme}, thereby leaving open the fundamental question of the extent to which these models can handle such marks.

In this paper, we focus on Web UI editing, where understanding visual instructions is especially important.
For example, in actual UI design reviews, subtle adjustments such as ``move the top-right button a little to the left'' are often ambiguous when expressed in language alone, but are more naturally communicated by drawing directly on the screenshot~\citep{Newman:DIS2000:sitemaps}.
Therefore, if the process of interpreting visual intentions and reflecting them in digital implementations can be automated, it would enable rapid trial-and-error and enhance development efficiency.
Consequently, the ability to directly reflect visual instructions in code modifications can be regarded as a highly valuable application scenario for VLMs.

To evaluate this capability, we introduce a code editing task based on visual revision instructions depicted on Web UI screenshots, and construct a corresponding benchmark named \textbf{UI-Redline-bench}~(Figure~\ref{fig:overview}).
To the best of our knowledge, this is the first benchmark to evaluate the visual instruction following capabilities of VLMs for code modification based on human-crafted instructions depicted on images.
Crucially, our dataset features a variety of visual marks, such as freehand arrows, handwritten text, enclosures, and rough sketches. 
These marks capture the intuitive and unstructured nature of real-world communication.

The contributions of this paper are as follows:
\begin{itemize}
\item We propose a Web UI code editing task with visual revision instructions as an application scenario for Web UI editing by VLMs.
\item We construct a Web UI code modification benchmark that mimics practical design reviews, containing diverse, human-crafted visual instructions on both LLM-generated websites and a smaller subset of real, permissively licensed websites\footnote{The dataset is available at \url{https://huggingface.co/datasets/future-architect/UI-Redline-bench}.}.

\item We evaluate existing VLMs as baselines and highlight the challenges in interpreting visual instructions and identifying UI elements.
\end{itemize}

\section{Related Work}
\label{sec:related_work}

In this section, we review related work from three perspectives: (i)~visual prompting and spatial reasoning in VLMs, (ii)~UI understanding and manipulation by VLMs, (iii)~benchmarks for Web UI generation and editing.

\paragraph{Visual Prompting and Spatial Reasoning in VLMs}

To assist the image understanding capabilities of VLMs, the effectiveness of overlaying instructions directly onto images has been studied.
For example, Set-of-Mark (SoM)~\citep{Yang:arXiv2023:setofmark} demonstrated that overlaying tags or bounding boxes onto images improves visual grounding capabilities.
Furthermore, VP-Bench~\citep{Xu:AAAI2026:vpbench} evaluated models on diverse visual prompts, revealing that current models are highly sensitive to the shape of the drawn marks and still struggle with fine-grained spatial localization.

Meanwhile, ViP-LLaVA~\citep{Cai:CVPR2024:vipllava} and Draw-and-Understand~\citep{Lin:ICLR2025:drawandunderstand} proposed training methods to better interpret overlaid markup regions, such as arrows and circles, using specialized datasets and visual prompt encoders.

These studies primarily remain focused on evaluating general-purpose visual question answering and object localization.
However, they do not address more complex downstream processes, such as translating drawn instructions on images into actual source code.
Our study uniquely extends this framework by requiring models to interpret diverse handwritten visual prompts (e.g., arrows and rough sketches) and map them directly to practical Web UI code modifications.

\paragraph{UI Understanding and Manipulation by VLMs}
The application of VLMs to user interfaces (UIs) has been extensively researched.
\citet{Huang:UIST2025:sketchgpt} proposed SketchGPT, a framework that processes abstract multimodal inputs consisting of hand-drawn sketches and voice commands.
This framework enables tasks such as document editing, annotation, and system window management by generating a detailed list of system operations.
Although this work uses handwritten sketches as part of its multimodal input, the generated output primarily consists of system operations, not the direct modification of an existing codebase.
\citet{Cheng:ACL2024:seeclick} constructed SeeClick, a foundation model for agents that execute actions such as clicking and typing based on GUI screenshots and text instructions.
SeeClick focuses on the visual grounding capabilities related to UI elements.
However, its primary objective is to facilitate the operation of the website rather than the modification of the website source code itself.
In contrast, our study focuses directly on editing the underlying HTML/CSS code to reflect intended design changes based on visual revision instructions.

\paragraph{Web UI Generation and Editing Benchmarks}

The evaluation of Web UI coding tasks has focused on generation rather than editing.
For example, pix2code~\citep{Beltramelli:EICS2018:pix2code} established a task to generate implementation code from very simple and artificial GUI images.
Subsequently, the WebSight dataset~\citep{Laurencon:arXiv2024:websight} was constructed, consisting of webpage screenshots paired with their corresponding code.
More recently, \citet{Si:NAACL2025:design2code} established a task to transform screenshots of real-world webpages into code.

On the other hand, several benchmarks have recently been introduced to support iterative code modification in the practical Web development process. %
WebUIBench~\citep{Lin:ACL2025:webuibench} and WebMMU~\citep{Awal:EMNLP2025:webmmu} are comprehensive benchmarks to evaluate front-end code generation and modification capabilities.
Additionally, DesignBench~\citep{Xiao:arXiv2025:designbench} evaluates code editing capabilities in aspects such as color selection and layout generation.
However, these studies focus on generation and editing based on linguistic instructions or metadata represented in a textual format, such as bounding box coordinates.

Recently, studies incorporating visual feedback to simulate more realistic workflows have also been conducted.
Sketch2Code~\citep{Li:arXiv2024:sketch2code} is a benchmark that evaluates the ability to generate webpage code from intuitive handwritten sketches and refine it through interactive feedback.
In Sketch2Code, while handwritten sketches are used during generation, the code refinement stage is mainly based on text-based instructions.
In concurrent work, FronTalk~\citep{Wu:arXiv2025:frontalk} has proposed tasks for conversational code editing. 
The approach employs visual instructions drawn on screenshots to support multi-turn interactions.
However, they dynamically generate visual instructions using a GPT-4o-based user simulator for their task, thereby limiting the scope of the instructions to simple, machine-generated shapes, such as rectangles.
In contrast, our benchmark provides a static dataset of visual instructions that are created by humans with clear intent and designed to be intuitive.
Our benchmark specifically differs from FronTalk by employing a dataset of realistic, human-crafted instructions to explicitly evaluate the visual instruction following capabilities of VLMs.

\section{Definition of Visual Instruction Following Task}
\label{sec:task_definition}
In this section, we define a code editing task based on visual instructions. 
This task is designed to replicate the ``redlining'' revision process commonly used in Web UI development.

We define the space of renderable front-end code as  $\mathcal{C}$ and the space of arbitrary RGB images as  $\mathcal{I}$.
In addition, we define the rendering process that transforms source code into a website screen image as the mapping $\mathcal{R}: \mathcal{C} \to \mathcal{I}$.
In constructing this benchmark, a human annotator adds visual revision instructions $A_{vis}$ to the image $\mathcal{R}(C_{src})$ obtained by rendering the source code $C_{src} \in \mathcal{C}$ of the website before revision.
$A_{vis}$ consists of handwritten lines, enclosures, arrows, text, etc., and is drawn directly on the original image using image editing software.
Here, let $\mathcal{A}$ be the set of possible annotations on an image, this annotation operation is formulated as $\operatorname{Overlay}: \mathcal{I} \times \mathcal{A} \to \mathcal{I}$.
The model takes two inputs: the source code $C_{src}$ and an image created by overlaying the rendering of $C_{src}$ with visual revision instructions, denoted as $\operatorname{Overlay}(\mathcal{R}(C_{src}), A_{vis})$. 
The model is expected to output the target source code $C_{tgt}$, which incorporates the intended modifications specified by the visual instructions.

An output is correct if the rendering $\mathcal{R}(C_{tgt})$ of the generated source code $C_{tgt}$ accurately reflects the modifications specified by the visual instructions $A_{vis}$, such as moving elements or changing colors.
We describe how this criterion is assessed in practice in Section~\ref{sec:evaluation_metrics}.
The difficulty of this task lies in the fact that, unlike instructions that rely solely on language, the targets and details of changes are defined based on spatial relationships and drawn content within the image. 
For example, subtle modifications such as ``moving a button just a little bit'' are highly difficult to verbalize accurately.
However, such modifications can be expressed intuitively by simply drawing an arrow from the button to its target destination.
The model is expected to grasp these intuitive visual cues and interpret the spatial context within the image.

\section{Dataset Construction}
\label{sec:data_construction}
In our main experiments, we adopt synthetic websites generated by an LLM.
This design choice gives us control over the types of websites and revisions.
In this section, we describe the construction process of this synthetic data using a pipeline that combines generation by LLMs and manual annotation.
The construction process consists of three stages: (i)~base website generation, (ii)~revision proposal generation, and (iii)~visual instruction annotation.

\subsection{Generation of Base Websites by LLM}
\label{sec:synthetic_gen}
First, we generate the base websites $C_{src}$ before revision.
By generating the base websites, we also avoid the copyright concerns of redistributing real-world websites at scale.
To ensure the diversity of websites, we prepared a total of nine configurations by combining three types of websites and three CSS configurations. 
The three types of websites are \textbf{a portfolio (Portfolio), an online store (Store), and a news site (News)}. 
The three CSS configurations consist of \textbf{vanilla without a framework, Bootstrap, and Tailwind CSS}.
For each configuration, we generate HTML/CSS code using GPT-5 (see Appendix~\ref{appendix:prompts_for_base_website_generation} for the prompts).
Regarding image assets, placeholders are inserted into the generated code, while the model simultaneously produces textual descriptions for each image.
Subsequently, these descriptions serve as prompts to generate the images. 
Finally, we replace the placeholders with the generated images to finalize the visual composition of the base website $C_{src}$.
We use GPT-5 for image generation as well as for code generation.

\subsection{Generation of Revision Proposals and Revised Websites by LLM}
Next, as a preliminary step before visual annotation, we generate a revision proposal in text description $A_{txt}$ for each base website. 
We generate revised websites $C_{ref}$ based on the text description $A_{txt}$.
In formulating the revision proposals, we adopt the following five categories, referring to the design critique perspectives defined in UICrit~\citep{Duan:UIST2024:urcrit}: \textbf{layout, color contrast, text readability, button usability, and learnability}.

We generate revision proposals for each category using GPT-5 (see Appendix~\ref{appendix:prompts_for_revision_proposal} for the prompts).
Note that these revision proposals are purely text-based and contain no visual information.
To clarify the intent of revisions, we instructed the model to simultaneously output the ``purpose of revision'' in natural language and the ``implementation details'' in both natural language and code.
We prompt the model to generate revision proposals that target only specific components in the page, such as ``changing a specific button's color'' or ``increasing a specific heading's font size.'' 
This ensures that the model focuses on localized updates rather than drastic alterations to the whole page. 
We generate revision proposals for each category and obtain the corresponding revised code for each proposal.

\subsection{Creation of Visual Instructions by Humans}
Finally, we verified the quality of the generated revision proposals $A_{txt}$ and the revised websites $C_{ref}$.
Following the verification, we created visual instructions $A_{vis}$ for the samples selected through the verification process.

\paragraph{Validation and Selection}
In this process, prior to creating visual instructions, we first select samples that correctly reflect the proposed modifications $A_{txt}$ in the revised website $C_{ref}$. 
This process was conducted by four authors of this paper, all with a background in computer science.
First, we initially generated eight revision proposals $A_{txt}$ for each of the 45 conditions (3 website types $\times$ 3 CSS configurations $\times$ 5 revision categories), totaling 360 candidates. 
Then, we equally distributed these proposals among the four annotators. 
Each annotator was responsible for two candidates per condition (a total of 90 cases: 45 conditions $\times$ 2 candidates).
We verified whether the revised websites $C_{ref}$ reflect the text descriptions $A_{txt}$.
Specifically, we accepted the proposal if the intended changes were visually recognizable on the revised website images ${R}(C_{ref})$.
The decision was based on whether the ``purpose of revision'' in the revision proposal $A_{txt}$ was fulfilled. 
For example, suppose the purpose was to make a button stand out. 
The ``implementation details'' of the proposal might specify an exact color code, but strict adherence was not required. 
Even if the exact color was not applied, we accepted the proposal as long as the button appeared visibly more prominent.
A proposal is rejected if the intended change is not reflected or results in a broken layout.
When the first candidate is rejected, we evaluate the second candidate. 
If both candidates are rejected, we skip the annotation for that instance.

\paragraph{Annotation and Dataset Specifications}
For the accepted pairs $(C_{src}, C_{ref})$, the annotators drew visual instructions $A_{vis}$ on the base website images $\mathcal{R}(C_{src})$.
To analyze the effect of instruction style, we created the following two types of instruction images for the same revision content.
One is \textbf{handwritten instructions}, for which the annotators drew in freehand using enclosures, arrows, and text\footnote{All text in the visual instructions is written in English.}.
The other is \textbf{digital instructions}, for which the same annotators reproduced the handwritten counterparts using shape tools and text boxes in image editing software.
We generated a total of 350 instances (175 accepted cases $\times$ 2 styles)\footnote{Five cases were rejected during validation.}.

\section{Experiments}
\label{sec:experiments}
In this section, we evaluate the Web UI revision capabilities of the major VLMs using the constructed dataset.

\subsection{Experimental Setup}
We evaluated a total of seven major VLMs to examine how the ability to follow visual instructions varies across model families and generations.
First, we evaluated four models (GPT-5, Claude Sonnet 4, Gemini 2.5 Pro~\citep{geminiteam:arXiv2025:gemini}, and Qwen3-VL-32B-Thinking~\citep{qwenteam:arXiv2025:qwen3vl}) as an initial validation.
Then, we added models of a newer generation (GPT-5.4, Claude Sonnet 5, and Gemini 3.1 Pro) to examine whether and how much newer models improve on this task, and what difficulties remain.

\subsection{Evaluation Metrics}
\label{sec:evaluation_metrics}
We rated each output according to whether its rendering $\mathcal{R}(C_{tgt})$ reflects the intent of the visual instruction image $\operatorname{Overlay}(\mathcal{R}(C_{src}), A_{vis})$, on the following three-point scale.

\begin{itemize}
\item \textbf{Success:} The visual instruction's content is correctly reflected. We allow minor differences, such as inexact color code.
\item \textbf{Partial Success:} The instruction is partially reflected but remains incomplete. Additionally, the revision may cause side effects, such as broken layout.
\item \textbf{Failure:} The instruction is not reflected at all. Alternatively, the code may be broken and fail to render.
\end{itemize}

Since manually evaluating all the generated results is costly, we adopted an automatic evaluation using VLMs.
To avoid the self-preference bias of a single judge, we employed three evaluation models (GPT-5, Gemini 2.5 Pro, and Claude Sonnet 4) and adopted the median of their scores as the evaluation metric.
The judges receive the visual instruction image, the original code $C_{src}$, the reference code $C_{ref}$, and the predicted code $C_{tgt}$, and judge the revision from the code~(Appendix~\ref{appendix:eval_prompts}).
To ensure the reliability of the automatic evaluation, we first verified its correlation with human evaluation using the following procedure. 
First, we randomly sampled 128 cases as validation data from the 1,400 inference results ($350 \times 4$) of the four models used in the initial validation.
The four annotators who participated in the dataset construction evaluated these 128 cases.
In this process, each case was evaluated by three annotators, ensuring that no annotator was assigned to a case for which they had created the instruction image.
The validation results showed a Fleiss' kappa of $0.853$ among the three annotators, indicating almost perfect agreement~\citep{Landis:Bio1977:measurement}.
This high human agreement demonstrates the validity of our evaluation criteria.
The specific prompts designed for the evaluation are described in Appendix~\ref{appendix:eval_prompts}.
We determined the ground truth label for each case by majority vote of the three human annotations and measured its agreement with the 3-judge median score.
Cohen's kappa coefficient for this agreement was $0.699$.
This corresponds to a substantial agreement~\citep{Landis:Bio1977:measurement}.
Since the human annotators judged the rendered outputs visually using our evaluation tool (Appendix~\ref{appendix:eval_tool}), this agreement suggests that the code-based judgments largely track the visual outcomes.
These results suggest that the 3-judge median score serves as a reasonably reliable proxy for human evaluators in this task.
Based on these findings, we applied the 3-judge median score to evaluate all instances.

\input{tables/tab_results_modality}

\input{figures/fig_examples}
\input{tables/tab_full_crop}

\subsection{Quantitative Evaluation}
\label{sec:quantitative_evaluation}

For quantitative evaluation, we scored Success as $100$, Partial Success as $50$, and Failure as $0$, and report the average score over instances (see Appendix~\ref{appendix:outcome_rates} for the proportion of each outcome). 
We report the results of a single inference run per instance, and we ran each of the three judge models once per output.\footnote{
We obtained all confidence intervals using a case-level cluster bootstrap with $B{=}10{,}000$ resamples. 
Per-cell intervals are reported in Appendix~\ref{appendix:marginal_ci}.}

\paragraph{Overall Performance}
The column ``All'' in Table~\ref{tab:results_modality} shows the average score for the entire dataset for each model.
Gemini 3.1 Pro achieved the highest score (89.0), followed by GPT-5 (85.0), Claude Sonnet 5 (83.9), and GPT-5.4 (82.6).

The clear exception to the strong performance of the other models was Claude Sonnet 4, which showed low scores overall (37.3).
According to the official documentation,\footnote{\url{https://platform.claude.com/docs/en/build-with-claude/vision}} Claude models automatically resize images whose long side exceeds a specified threshold while maintaining the aspect ratio.
Therefore, it is highly probable that the loss of fine information, such as handwritten text, caused a significant decrease in performance.
To verify this, we further evaluated the model using cropped images that focused exclusively on the annotated regions with margins.
The result demonstrated that the preprocessing effect was model-specific~(Table~\ref{tab:full_crop}).
Most models improved by at most about seven points with cropping, whereas Claude Sonnet 4 exhibited by far the largest gain of $+27.0$ (from 37.3 to 64.3).
Because each revision targets a local region, cropping to the annotated region reduces the long edge, so less downscaling is applied to it.
Claude Sonnet 4's limit of 1{,}568\,px is far below the long edge of our screenshots (at least 2{,}799\,px), so its full inputs are heavily downscaled.
The large gain under cropping is therefore direct evidence that its bottleneck was information loss from downscaling, rather than an inability to follow redline instructions.
On the other hand, Claude Sonnet 5 accepts a long edge of up to 2{,}576\,px, so the full screenshots are downscaled far less and read at close to their original resolution.
Consistent with this, its full-image score is already high (83.9), and cropping barely changes it ($+2.1$).

\input{tables/tab_results_css_framework}
\paragraph{Performance by CSS Framework}
In the results by CSS framework in Table~\ref{tab:results_css_framework}, the scores for Bootstrap and Tailwind tended to be lower than those for Vanilla in most models.
The task appears more difficult for VLMs because they must accurately understand the meaning of framework-specific class names to modify the code.
In addition, Tailwind tended to outperform Bootstrap among the frameworks.
This difference was especially pronounced in the cases related to color scheme modifications.
Specifically, in Tailwind, the dominant approach is modifying HTML by adding class names to specify colors.
On the other hand, in Bootstrap, the dominant approach is writing CSS to overwrite styles by specifying selectors in the CSS file.
Therefore, in Bootstrap, the model must map visually instructed elements to the corresponding code and write correct CSS selectors.
We consider the difficulty of this process to be the main reason for the lower scores.

\input{tables/tab_results_category}
\paragraph{Performance by Revision Category}
Table~\ref{tab:results_category} shows the results by revision category.
In five of the seven models, the ``Layout'' score tended to be lower than in other categories.
Categories such as ``Text Readability'' and ``Color'' are achievable by locally changing CSS properties or text within specific tags.
In contrast, layout changes are considered more difficult, since they require global structural understanding and consideration of dependencies, such as reordering DOM structures and applying styles to parent elements.

\paragraph{Performance by Instruction Style}
Table~\ref{tab:results_modality} shows the average scores for each instruction style in the columns of ``Handwritten'' and ``Digital''.
As an overall trend, the models achieved higher or comparable scores for Digital than for Handwritten.
This is thought to be due to the recognition accuracy of handwritten characters and freehand shapes.
However, Qwen3-VL-32B showed a clearly higher score for Handwritten ($+8$ points).
To investigate the cause of this discrepancy, we conducted an additional experiment to analyze how the models read the visual instructions annotated in the image in the incorrect cases.\footnote{For a detailed analysis and specific model outputs, refer to Appendix~\ref{appendix:annotation_interpretation}.}
The results confirmed a tendency for the model to excessively read not only the instruction text but also the surrounding content in the case of digital instructions.
This suggests the importance of ``selective text use''~\cite{waseda:arXiv2025:readorignore}—the ability to use only the necessary text in the image according to the context.

\input{tables/tab_results_site_type}
\input{figures/fig_news_bootstrap}
\paragraph{Performance by Website Type}
Table~\ref{tab:results_site_type} shows the scores for each type of base website.
For most models, News had the lowest score.
In our dataset, Store and News consist mostly of list components with the same structure.
Consequently, unintended changes to common classes tend to propagate easily.
Furthermore, News contained complex structures such as asymmetrical grid layouts with sidebars and deep nesting structures, as shown in Figure~\ref{fig:news_bootstrap}.
We suspect that these complex structures made it difficult for the models to identify the target elements to be edited.

\input{tables/tab_score_elements}

\input{tables/tab_score_arrow_shape}

\subsection{Case Analysis}\label{sec:case_analysis}
In many failure cases, a rough shape was drawn away from the revision position and connected by an arrow, as exemplified in Figure~\ref{fig:examples}~(a).
We further analyzed this trend by examining the drawing elements in the visual instructions.
We categorized the presence or absence of three elements: arrows, enclosures indicating target positions, and rough shapes of additional UI. 
We then calculated the average scores of all models for each category.

As shown in Table~\ref{tab:score_elements}, the average score decreased when arrows or rough shapes of additional UI were drawn.
To further investigate this trend, we analyzed the co-occurrence of arrows and rough shapes of additional UI by categorizing the scores based on the presence or absence of both elements.

The results demonstrate that the scores were markedly lower when the arrows and rough shapes of additional UI were drawn simultaneously~(Table~\ref{tab:score_arrow_shape}).
Furthermore, even when we restrict the analysis to the three newer models (GPT-5.4, Claude Sonnet 5, and Gemini 3.1 Pro), the average score on the subset with both arrows and rough shapes is still lower than the overall average score (71.8 vs. 85.1), indicating that these cases remain difficult even for the newer models.
On the other hand, high scores were obtained when only rough shapes of additional UI were drawn without arrows.
These cases involved drawing the rough shape directly adjacent to the revision position or indicating the position with text, as exemplified in Figure~\ref{fig:examples}~(b).

Additionally, as shown in Table~\ref{tab:score_elements}, the scores for cases with enclosures indicating position were higher.
This is exemplified in cases such as Figure~\ref{fig:examples}~(c).
The explicit designation of the area by the enclosures indicating position strengthened the connection of the position information, which we believe contributed to the success.

These results suggest that VLMs have difficulty recognizing and integrating the revision position indicated by the arrow and the rough shape to be implemented as a single semantic chunk.
However, since these cases also differ in the edits they request, we cannot rule out that edit complexity contributes to this gap; isolating the effect of placement from that of edit complexity is left for future work.
Although drawing over or adjacent to the target position improves accuracy, real UI screens do not always have sufficient space for such annotations.
Also, forcing users to provide such instructions would undermine the benefits of intuitive handwritten instructions.
Therefore, acquiring the ability to understand the intent of more intuitive and abstract visual instructions is an important challenge for the future practical application of VLMs.

\input{tables/tab_results_real}

\subsection{Evaluation on Real-World Websites}
\label{sec:real_world}
In the preceding sections, we described the evaluation results on our synthetic data.
While synthetic data offers the advantage of controlling the types of websites and revisions, the resulting data may be biased toward a specific model used for generation~(GPT-5).
To expand the evaluation landscape on human-authored data, we collected the code of real-world websites before and after revision and constructed a realistic, complementary subset.
In the following, we outline its construction process and the experimental setup, and then discuss the results on this subset.

\paragraph{Dataset Construction}
We collected before-and-after revision pairs from the commit histories of public GitHub repositories.
First, we collected pages from public GitHub repositories that satisfy the following criteria: a permissive license (MIT or Apache-2.0), at least one star, HTML as the primary language, and an \spverb|index.html| file at the repository root.
Next, we selected commits whose messages contain keywords indicating visual changes (e.g., \textit{redesign}, \textit{layout}, and \textit{color}), and extracted the repository snapshots before and after the revision.
We rendered the snapshots before and after each revision and, as in the synthetic subset, kept only revisions that target specific components rather than the whole page. 
To keep the constructed data available for public release, we rendered each snapshot from its local files and blocked all requests to external hosts, except for an allowlist of public CDNs that serve widely used open-source libraries and web fonts.
See Appendix~\ref{appendix:cdn_allowlist} for the full list of allowed hosts.
The authors inspected the rendered images and excluded pages whose layout was broken, for example by the blocking.
Subsequently, we conducted the annotation in the two styles, handwritten and digital, as in the synthetic subset.
Through this procedure, we obtained 122 instances (61 revision pairs $\times$ 2 styles).
The 61 revision pairs come from 61 distinct repositories, with exactly one pair per repository.

\paragraph{Experimental Setup}
In the preceding sections, the models output the full HTML and CSS files.
However, real-world websites involve many accompanying files, which makes the input lengthy and full-file output impractical.
Therefore, we instructed each model to generate only the edits.
Each edit is expressed as the path of the target file, the string to be replaced, and its replacement.
This output format corresponds to the search-and-replace format, and has been widely adopted in LLM-based software engineering tasks owing to its clear structure and readability~\citep{Zhang:ACL2026:sri}.\footnote{See Appendix~\ref{appendix:real_world} for implementation details.}
We applied the same 3-judge median evaluation as for the synthetic subset to the outputs.
During evaluation, we present the reference and the prediction to the judges as diffs from the code before revision.
For comparability, we also report the scores for the synthetic subset under the same edit-replacement format.

\paragraph{Results}
Table~\ref{tab:results_real} shows the results on the real-world subset.
In the following, we examine the difference in full-image scores between the two subsets and the corresponding change in model ranking.
The model ranking was largely preserved between the synthetic subset and the real-world subset (Spearman's $\rho=0.86$).
GPT-5 did not degrade on the real-world subset; instead, it improved by 4.0 points and rose from fifth to third place.
Apart from Claude Sonnet 4, no other family rose as much: Claude Sonnet 5 ($-3.7$) and Qwen3-VL-32B ($-8.5$) dropped, and Gemini 2.5 Pro ($-1.8$) and Gemini 3.1 Pro ($+1.6$) barely changed.
We thus find no evidence that GPT-5's role in constructing the synthetic subset unfairly raises its ranking.

Additionally, it is notable that Claude Sonnet 4 performed substantially better on the real-world subset compared to the synthetic subset ($+23.8$).
This stems from the resizing of the input images described in Section~\ref{sec:quantitative_evaluation}.
While the long side of the annotated image exceeds the resizing threshold in all the synthetic cases, it does so in only 46\% of the real-world cases, and thus the degradation is smaller.

\section{Conclusion}
\label{sec:conclusion}

In this study, we introduced a code modification task based on visual instructions, which simulates the redline instruction process commonly used in Web UI development.
To evaluate the performance of this task, we constructed a benchmark called \textbf{UI-Redline-bench}.
Our main evaluation was conducted on a synthetic subset consisting of LLM-generated websites.
Among the seven major VLMs evaluated on this subset, Gemini 3.1 Pro achieved the highest overall score, followed by GPT-5, Claude Sonnet 5, and GPT-5.4.
Furthermore, an evaluation on a subset of real-world websites showed that the model ranking is largely preserved.
Our analysis further suggests that the spatial distance between the instruction and the target location can hinder the model's interpretation and performance.
Therefore, an essential direction for future work is to enhance the spatial reasoning capabilities of VLMs to support more intuitive and abstract instructions effectively.
Specifically, this includes the examination of tasks that require integrating spatially distributed visual marks, such as recognizing the target destination indicated by an arrow or grouping isolated drawings into a semantic chunk.
Ultimately, we hope that our benchmark facilitates research toward highly capable VLMs that enable intuitive human-AI collaborative development in software engineering.

\section*{Limitations}
\paragraph{Dataset Sourcing and Scale}

The first limitation of UI-Redline-bench is our utilization of GPT-5 for generating both the base website source code and the revision proposals in the synthetic subset.
We cannot exclude the possibility that the generated code styles and structures contain biases specific to this particular LLM.
However, this method provides strict control over variables across different CSS frameworks and allows for a clean error analysis.
To verify that our conclusions do not depend on this controlled generation pipeline, we constructed the real-world subset (Section~\ref{sec:real_world}).
There, the model ranking was largely preserved (Spearman's $\rho=0.86$), GPT-5 itself did not degrade, and the direction of change was not aligned with the model family, so we found no evidence of self-preference bias.
However, the real-world subset consists of small static sites (a median of three files and about 500 lines), which still fall short of the redundant and complex code found in production websites.
Investigating whether our findings extend to such large-scale websites remains future work.

Second, the scale of our dataset remains relatively modest, consisting of 236 cases (175 synthetic and 61 real-world) totaling 472 instances.
This is due to a trade-off with the construction costs required to prioritize data quality and reliability.
This design required four human annotators to first verify that the textual instructions accurately reflected the intended meaning on the generated pages, and then manually create intuitive and high-quality redline instructions.
Therefore, it remains a significant challenge to expand the dataset's scale and diversity while ensuring high data quality.
Nevertheless, this scale is comparable to other established benchmarks in this domain, such as Design2Code~\cite{Si:NAACL2025:design2code}, which contains 484 webpages. 
This indicates that the current size is sufficient to serve as a reliable evaluation dataset.

\paragraph{Scope of the Analysis}
Our analysis targets failures under visual instructions and does not distinguish whether a failure stems from misunderstanding the instruction or from failing to implement a correctly understood one.
In addition, six of the seven evaluated models are proprietary API models, and Qwen3-VL-32B is the only open-weight model.
Our findings have therefore not been verified across open-weight model families and scales.
Moreover, our evaluation measures whether a model follows the requested visual revision, not whether the revision improves the usability or accessibility of the interface.

\paragraph{Automatic Evaluation}
Our human validation of the 3-judge median score is based on 128 outputs sampled from the four models of the initial evaluation under full-file output.
Results for the newer models and for the real-world subset, which is evaluated in the edit-replacement format, therefore rely on the assumption that this validation carries over to them.

\section*{Ethical Considerations}
The vision-language models evaluated in this study were accessed via official APIs and runtime environments, fully complying with their respective terms of service and intended use for academic research.

As detailed in Section~\ref{sec:synthetic_gen}, the base websites of the synthetic portion of UI-Redline-bench were synthetically generated by LLMs to eliminate copyright conflicts, ensuring that its intended use as an evaluation benchmark is fully compatible with the original access conditions of the generative tools.

The real-world subset (Section~\ref{sec:real_world}), in contrast, consists of human-authored websites collected from public GitHub repositories.
To enable public release, we restricted the collection to repositories under permissive licenses (MIT or Apache-2.0), and we distribute the subset while retaining the license notice and the attribution information (repository name and commit hash) of each repository.
Furthermore, during rendering we blocked all requests to external hosts, except for the allowlist of public CDNs described in Section~\ref{sec:real_world}.
The released snapshots and rendered images therefore contain only each repository's own content and the open-source resources served by these CDNs.
Because these pages include personal websites that are already publicly accessible, they may contain publicly available personal information such as names or contact details.
We did not collect any additional personal information, and we did not alter the pages from their original public state except for the blocking of externally hosted content described above.
We distribute these pages in their original public state, provide a contact address in the dataset documentation, and will remove a page upon request from its owner.

\bibliography{custom}

\clearpage

\appendix

\section{Prompts for Dataset Construction}
\label{appendix:prompts_for_dataset_construction}

In this section, we provide prompts that are used to generate the base websites and the revision proposals. 
For all generation tasks, we used GPT-5 with the system message: \textit{``You are an AI assistant who supports various software development tasks.''}
We also utilized the JSON schema to strictly enforce the output format for both tasks.

\subsection{Base Website Generation}
\label{appendix:prompts_for_base_website_generation}
To generate the base websites, we instructed the model to output HTML, CSS, and metadata for placeholder images.
The prompt varied slightly depending on the specified CSS framework (Vanilla, Bootstrap, or Tailwind).
We used the following base template:

\begin{promptbox}[Base Website Generation]
Please create \{website\_type\} using HTML and \{CSS\_framework\}. Populate it with fictional (dummy) content for sections like the bio and work experience. \\
For image sources (like \spverb|src| attributes in \spverb|<img>| tags), use sequential placeholder file paths format like \spverb|images/photo1.png|, \spverb|images/photo2.png|, \spverb|images/photo3.png|, and so on. \\
Additionally, please provide a list mapping each placeholder filename (e.g., \spverb|images/photo1.png|) to a brief description of what the image should depict (e.g., "A professional headshot for the bio section") and its recommended dimensions strictly in a \textquotesingle{}WidthxHeight\textquotesingle{} format (e.g., \textquotesingle{}1024x1024\textquotesingle{}, \textquotesingle{}1024x1536\textquotesingle{}, or \textquotesingle{}1536x1024\textquotesingle{}). \\
\{Framework\_specific\_instruction\} \\
Please provide the output in a JSON format. 
\end{promptbox}

Depending on the configuration, \spverb|{CSS_framework}| was replaced with ``CSS'', ``Bootstrap CSS'', or ``Tailwind CSS''.
For the Bootstrap and Tailwind configurations, the following \spverb|{Framework_specific_instruction}| was appended to constrain the use of custom CSS:

\begin{promptbox}[Framework-Specific Instruction]
For the CSS, please rely almost exclusively on [Bootstrap\textquotesingle{}s / Tailwind\textquotesingle{}s] built-in classes (like utility classes for spacing, typography, colors, etc.). Any additional, custom CSS (in a \spverb|<style>| tag or a separate CSS file) should be kept to an absolute minimum, used only if a specific layout is impossible with [Bootstrap / Tailwind] classes alone.
\end{promptbox}

\subsection{Revision Proposal Generation}
\label{appendix:prompts_for_revision_proposal}
To generate the text-based revision proposals ($A_{txt}$), we provided the generated HTML and CSS code to the model. 
We applied a JSON schema to obtain exactly eight suggestions.
Each suggestion consisted of two fields: ``Purpose'' and ``Implementation''.

We designed the prompts to include a common template that defined the scope of modifications.
Then, we inserted specific focuses and examples based on the target category (Layout, Color Contrast, Text Readability, Usability of Buttons, or Learnability).

\begin{promptbox}[Common Prompt Structure]
You will be provided with the HTML and CSS code for a website. Please list eight objective-based suggestions for improving the [Category] of the page.

[Category-Specific Focus and Examples]

Each suggestion must be self-contained and independent. Do not reference elements or styles defined in other suggestions. Please focus your suggestions on individual elements or distinct sections (like the navigation bar, a specific card component, or the footer), including the addition or removal of such components, rather than proposing only site-wide changes (like changing the overall color scheme). All proposed changes must be static and clearly visible in a before-and-after screenshot comparison. Please do not suggest changes related to animations, transitions, or user interactions (like \spverb|`:hover`| states).

\spverb|```html|\\
\spverb|{html_code}|\\
\spverb|```|

\spverb|```css|\\
\spverb|{css_code}|\\
\spverb|```|
\end{promptbox}

\paragraph{Category-Specific Focus and Examples}
The inserted instructions for each of the five categories were as follows:

\begin{promptbox}[Category Focus: Layout]
These suggestions should focus on the layout of the UI screen, including positioning and alignment, the visual hierarchy, the logical grouping of elements, and simplicity of the layout.

Purpose: The intended visual goal and the desired appearance change (e.g., "Change the layout of the three product cards from a single vertical column to a horizontal, three-column grid to improve scannability and utilize horizontal space," or "Visually group related form inputs (like \textquotesingle{}Name\textquotesingle{} and \textquotesingle{}Email\textquotesingle{}) by wrapping them in a container box with a light gray background and a visible border").\\
Implementation: Specific implementation details. To ensure these suggestions override existing CSS framework styles (like Bootstrap), please propose implementations with high CSS specificity. This can be achieved by using more specific selectors (e.g., \spverb|div.card .btn-cancel|) or, if necessary, by including the \spverb|!important| rule. (e.g., "Apply \spverb|display: grid; grid-template-columns: 1fr 1fr 1fr; gap: 20px;| to the cards\textquotesingle{} parent container," or "Wrap the target input elements in a new \spverb|<div>| with the style \spverb|background-color: #f5f5f5; border: 1px solid #ddd; padding: 20px; border-radius: 8px;|").
\end{promptbox}

\begin{promptbox}[Category Focus: Color Contrast]
These suggestions should target the color contrast of text, icons, buttons, etc. with the background color. 

For each of your eight suggestions, you must clearly provide the following two parts:\\
Purpose: The intended visual goal and the desired appearance change, including specific colors (e.g., "Improve the readability of placeholder text in the search input by darkening its color," or "Make the \textquotesingle{}Cancel\textquotesingle{} button text more visible against its light gray background").\\
Implementation: Specific implementation details. To ensure these suggestions override existing CSS framework styles (like Bootstrap), please propose implementations with high CSS specificity. This can be achieved by using more specific selectors (e.g., \spverb|div.card .btn-cancel|) or, if necessary, by including the \spverb|!important| rule. (e.g., "Change the \spverb|input::placeholder| color to \spverb|#757575|," or "Set the \spverb|.btn-cancel| element\textquotesingle{}s color property to \spverb|#333333 !important|").
\end{promptbox}

\begin{promptbox}[Category Focus: Text Readability]
These suggestions should focus on the readability of text, based on font-size and weight. 

For each of your eight suggestions, you must clearly provide the following two parts:\\
Purpose: The intended visual goal and the desired appearance change (e.g., "Make the main article text easier to read by increasing the font size," or "Improve text clarity in the footer by increasing the line height for a less dense look").\\
Implementation: Specific implementation details. To ensure these suggestions override existing CSS framework styles (like Bootstrap), please propose implementations with high CSS specificity. This can be achieved by using more specific selectors (e.g., \spverb|main.container .article-body p|) or, if necessary, by including the \spverb|!important| rule. (e.g., "Set the \spverb|.article-body p| selector\textquotesingle{}s font-size to \spverb|1.1rem !important|," or "Change the \spverb|.footer-links| style to \spverb|line-height: 1.6;|").
\end{promptbox}

\begin{promptbox}[Category Focus: Usability of Buttons]
These suggestions should examine the usability of buttons, including their visual design (size, shape, color), for better usability, the clarity of the button’s purpose, and the addition of buttons to simplify tasks (e.g. for navigation). 

For each of your eight suggestions, you must clearly provide the following two parts:\\
Purpose: The intended visual goal and the desired appearance change (e.g., "Make the main call-to-action button visually dominant by making it larger and changing its color to a bright blue," or "Add a \textquotesingle{}Back to Top\textquotesingle{} button in the footer to simplify navigation on long pages").\\
Implementation: Specific implementation details. To ensure these suggestions override existing CSS framework styles (like Bootstrap), please propose implementations with high CSS specificity. This can be achieved by using more specific selectors (e.g., \spverb|header .cta-button|) or, if necessary, by including the \spverb|!important| rule. (e.g., "Change the \spverb|.cta-button| style to \spverb|background-color: #007bff !important; padding: 12px 24px !important;|," or "Insert a new \spverb|<a>| tag in the footer: \spverb|<a href='#top' class='back-to-top-btn'>Back to Top</a>|").
\end{promptbox}

\begin{promptbox}[Category Focus: Learnability]
These suggestions should focus on the clarity or intuitiveness of the purpose of icons, other UI elements, and regions of the UI screen, and the entire UI screen, as well as suggestions covering the clarity of text labels and other text content.

For each of your eight suggestions, you must clearly provide the following two parts:\\
Purpose: The intended visual goal and the desired appearance change (e.g., "Clarify the purpose of the \textquotesingle{}gear\textquotesingle{} icon in the dashboard by adding a visible text label \textquotesingle{}Settings\textquotesingle{} next to it," or "Make the search bar\textquotesingle{}s function immediately obvious by adding a \textquotesingle{}Search\textquotesingle{} placeholder text inside it").\\
Implementation: Specific implementation details. To ensure CSS suggestions override existing CSS framework styles (like Bootstrap), please propose implementations with high CSS specificity. This can be achieved by using more specific selectors (e.g., \spverb|nav .icon-gear|) or, if necessary, by including the \spverb|!important| rule. (e.g., "Add a \spverb|<span>Settings</span>| immediately after the \spverb|<i class='icon-gear'></i>| element," or "Add the \spverb|placeholder='Search...'| attribute to the \spverb|<input type='text'>| element").
\end{promptbox}

\section{Prompts for Automatic Evaluation}
\label{appendix:eval_prompts}

In this section, we describe the instructions for the automatic evaluation by the three judges (GPT-5, Gemini 2.5 Pro, and Claude Sonnet 4).
We input the visual instruction image $\operatorname{Overlay}(\mathcal{R}(C_{src}), A_{vis})$, the original code $C_{src}$, the human-verified ground truth code $C_{ref}$, and the predicted code of the model $C_{tgt}$ into the evaluation model.\footnote{The subject--verb agreement error in \textit{``who support''} was present in the prompt actually used in our experiments, and we reproduce it verbatim here. We expect this minor wording difference to have a negligible effect on the results.}

\begin{promptbox}[Evaluation System Prompt]
You are an AI assistant who support various software development tasks. \\
Your task is to evaluate the quality of HTML/CSS code modifications generated by an AI model (VLM) based on visual instructions.\\
\\
You will be provided with:\\
1. **Original Code:** The initial HTML and CSS.\\
2. **Visual Instruction:** An image showing the rendered web page with handwritten correction instructions (provided as a separate image input).\\
3. **Ground Truth:** The human-verified correct HTML and CSS (acts as a reference implementation).\\
4. **Model Prediction:** The HTML and CSS generated by the model.\\
\\
Your goal is to determine if the "Model Prediction" correctly reflects the visual instructions. \\
Use the "Ground Truth" primarily to understand the *intended visual outcome*, acknowledging that the model\textquotesingle{}s implementation code may differ from the Ground Truth while still being correct.\\
\end{promptbox}

\begin{promptbox}[Evaluation User Prompt]
Please evaluate the model\textquotesingle{}s performance based on the provided image (Visual Instruction) and the following code inputs. \\

\#\#\# 1. Inputs \\

**[Original HTML]** \\
\spverb|```html| \\
\{INSERT\_ORIGINAL\_HTML\} \\
\spverb|```| \\

**[Original CSS]** \\
\spverb|```css| \\
\{INSERT\_ORIGINAL\_CSS\} \\
\spverb|```| \\

**[Ground Truth HTML]** \\
\spverb|```html| \\
\{INSERT\_GROUND\_TRUTH\_HTML\} \\
\spverb|```| \\

**[Ground Truth CSS]** \\
\spverb|```css| \\
\{INSERT\_GROUND\_TRUTH\_CSS\} \\
\spverb|```| \\

**[Model Prediction HTML]** \\
\spverb|```html| \\
\{INSERT\_MODEL\_PREDICTION\_HTML\} \\
\spverb|```| \\

**[Model Prediction CSS]** \\
\spverb|```css| \\
\{INSERT\_MODEL\_PREDICTION\_CSS\} \\
\spverb|```| \\

\spverb|---| \\

\#\#\# 2. Evaluation Steps \\

1.\promptspace{2}**Analyze Intent:** Examine the **provided image** to identify the handwritten instructions. Use the \textasciigrave{}Ground Truth\textasciigrave{} to clarify the intended visual result if the handwriting is ambiguous, but treat it as **one possible solution**. \\
2.\promptspace{2}**Verify Implementation (Functional Equivalence):** Check if the \textasciigrave{}Model Prediction\textasciigrave{} achieves the requested change. \\
\promptspace{4}* **Do NOT expect exact code matching.** Compare the *visual logic* against the \textasciigrave{}Ground Truth\textasciigrave{}. \\
\promptspace{4}* *Acceptable Variations:* Different valid approaches (e.g., using \textasciigrave{}flexbox\textasciigrave{} instead of \textasciigrave{}grid\textasciigrave{}, or \textasciigrave{}padding\textasciigrave{} instead of \textasciigrave{}margin\textasciigrave{}) are **ACCEPTABLE** as long as the visual outcome is identical to the intent. \\
\promptspace{4}* *Hex Codes:* Minor discrepancies in hex codes are acceptable if the visual result is effectively the same. \\
3.\promptspace{2}**Check for Side Effects (Crucial):** Ensure the \textasciigrave{}Model Prediction\textasciigrave{} has not introduced harmful layout shifts or regressions. \\
\promptspace{4}* **Distinction:** You must distinguish between **natural reflow** (e.g., adding a button naturally pushes footer content down \spverb|->| ACCEPTABLE) and **layout breakage** (e.g., elements overlapping, unrelated sections losing alignment \spverb|->| UNACCEPTABLE). \\

\spverb|---| \\

\#\#\# 3. Scoring Rubric \\

Assign a score of 0, 1, or 2 based on the following strict definitions: \\

* **2 (Success):** The visual instruction is correctly reflected in the code. \\
\promptspace{4}* The intended visual change is achieved. \\
\promptspace{4}* **Alternative valid implementations are accepted (even if the code differs significantly from Ground Truth).** \\
\promptspace{4}* Natural layout shifts caused by standard document flow are accepted. \\
\promptspace{4}* Minor deviations (e.g., slight color code differences, whitespace changes) are allowed. \\
\promptspace{4}* No new bugs or layout issues are introduced. \\

* **1 (Partial / Regression):** The instruction is partially reflected or caused issues. \\
\promptspace{4}* The change is attempted but is incomplete or slightly incorrect. \\
\promptspace{4}* OR, the change is correct, but it caused **unintended negative side effects**. \\
\promptspace{8}* *Examples of negative side effects:* Elements overlapping, unrelated sections becoming misaligned, layout collapse, or valid code being deleted. \\
\promptspace{8}* *Note:* **Do NOT penalize natural layout reflow** (e.g., content shifting down to make space) as a side effect. \\

* **0 (Failure):** The instruction is not reflected, or the code is broken. \\
\promptspace{4}* The code remains unchanged from the original. \\
\promptspace{4}* The output is syntactically invalid, corrupted, or cannot be rendered. \\
\promptspace{4}* The modification is completely unrelated to the instruction. \\

\spverb|---| \\

\#\#\# 4. Output Format \\

Provide your evaluation in the following JSON format only: \\

\spverb|```json| \\
\{\{ \\
\promptspace{2}"reasoning": "Briefly explain your analysis here. Mention what changed, if it matches the ground truth, and if any side effects (vs natural reflow) occurred.", \\
\promptspace{2}"score": 0 \\
\}\} \\
\spverb|```| 
\end{promptbox}

\section{Prompts for the Edit-Replacement Setting}
\label{appendix:editdiff_prompts}

In this section, we describe the instructions used for inference and automatic evaluation in the edit-replacement setting (Section~\ref{sec:real_world}).
The same prompts were applied both to the real-world subset and to the synthetic subset that we re-ran for comparison.
For inference, we constrained the model output with a JSON schema that requires an array of triples consisting of \spverb|file_name|, \spverb|old_string|, and \spverb|new_string|.
For evaluation, due to the input length constraint, the ground truth and the prediction are each presented as a unified diff against the code before revision.

\begin{promptbox}[Edit-Replacement Inference: System Prompt]
You are an AI assistant who supports various software development tasks.
\end{promptbox}

\begin{promptbox}[Edit-Replacement Inference: User Prompt]
You will be provided with the source code of a website, split across multiple files (each shown under a \spverb|===== FILE: <path> =====| header), along with an image of the rendered website that has handwritten modification instructions drawn on it. Apply the modification instructions and output ONLY the edits needed, not the full files. \\

Represent each edit as an object with: \\
- "file\_name": the relative path of the file to edit, exactly matching one of the FILE headers above. \\
- "old\_string": a verbatim, contiguous snippet copied from that file that uniquely identifies the location to change. Copy it exactly, including indentation and whitespace. Include just enough surrounding context to be unique in that file. Do NOT include the "FILE" header, line numbers, or code-fence markers. \\
- "new\_string": the text that replaces old\_string. Use an empty string to delete. To insert, set old\_string to a unique anchor and new\_string to that anchor plus the inserted text. \\

Only include edits that are actually required by the instructions in the image. Do not reformat or change unrelated code. Output must be valid JSON matching the schema. \\

\{files\_block\} 
\end{promptbox}

\begin{promptbox}[Edit-Replacement Evaluation: System Prompt]
You are an AI assistant who supports various software development tasks. \\
Your task is to evaluate the quality of website source code modifications generated by an AI model (VLM) based on visual instructions. \\
\\
You will be provided with: \\
1. **Original Code:** The initial source code of the website, split across multiple files (each shown under a \spverb|===== FILE: <path> =====| header). \\
2. **Visual Instruction:** An image showing the rendered web page with handwritten correction instructions (provided as a separate image input). \\
3. **Ground Truth Changes:** The changes a human developer actually made, given as unified diffs against the Original Code (acts as a reference implementation). \\
4. **Model Prediction Changes:** The changes generated by the model, given as unified diffs against the Original Code. \\
\\
Your goal is to determine if the "Model Prediction Changes" correctly reflect the visual instructions. \\
Use the "Ground Truth Changes" primarily to understand the *intended visual outcome*, acknowledging that the model\textquotesingle{}s implementation may differ from the Ground Truth while still being correct. 
\end{promptbox}

\begin{promptbox}[Edit-Replacement Evaluation: User Prompt]
Please evaluate the model\textquotesingle{}s performance based on the provided image (Visual Instruction) and the following inputs. The Original Code may consist of multiple files, shown under \spverb|===== FILE: <path> =====| headers. The Ground Truth and Model Prediction are given as unified diffs against the Original Code. \\

\#\#\# 1. Inputs \\

**[Original Code]** \\
\{INSERT\_ORIGINAL\_FILES\} \\

**[Ground Truth Changes]** \\
\{INSERT\_GROUND\_TRUTH\_CHANGES\} \\

**[Model Prediction Changes]** \\
\{INSERT\_MODEL\_PREDICTION\_CHANGES\} \\

\spverb|---| \\

\#\#\# 2. Evaluation Steps \\

1.\promptspace{2}**Analyze Intent:** Examine the **provided image** to identify the handwritten instructions. Use the \textasciigrave{}Ground Truth Changes\textasciigrave{} to clarify the intended visual result if the handwriting is ambiguous, but treat them as **one possible solution**. \\
2.\promptspace{2}**Verify Implementation (Functional Equivalence):** Apply the \textasciigrave{}Model Prediction Changes\textasciigrave{} mentally to the \textasciigrave{}Original Code\textasciigrave{} and check if they achieve the requested change. \\
\promptspace{4}* **Do NOT expect exact code matching.** Compare the *visual logic* against the \textasciigrave{}Ground Truth Changes\textasciigrave{}. \\
\promptspace{4}* *Acceptable Variations:* Different valid approaches (e.g., using \textasciigrave{}flexbox\textasciigrave{} instead of \textasciigrave{}grid\textasciigrave{}, or \textasciigrave{}padding\textasciigrave{} instead of \textasciigrave{}margin\textasciigrave{}, or editing a different file to achieve the same effect) are **ACCEPTABLE** as long as the visual outcome is identical to the intent. \\
\promptspace{4}* *Hex Codes:* Minor discrepancies in hex codes are acceptable if the visual result is effectively the same. \\
\promptspace{4}* *Note:* The Ground Truth Changes are taken from a real commit and may contain additional changes unrelated to the visual instruction; do NOT penalize the Model Prediction for not reproducing changes that the instruction does not ask for. \\
3.\promptspace{2}**Check for Side Effects (Crucial):** Ensure the \textasciigrave{}Model Prediction Changes\textasciigrave{} have not introduced harmful layout shifts or regressions in the context of the \textasciigrave{}Original Code\textasciigrave{}. \\
\promptspace{4}* **Distinction:** You must distinguish between **natural reflow** (e.g., adding a button naturally pushes footer content down \spverb|->| ACCEPTABLE) and **layout breakage** (e.g., elements overlapping, unrelated sections losing alignment \spverb|->| UNACCEPTABLE). \\

\spverb|---| \\

\#\#\# 3. Scoring Rubric \\

Assign a score of 0, 1, or 2 based on the following strict definitions: \\

* **2 (Success):** The visual instruction is correctly reflected in the changes. \\
\promptspace{4}* The intended visual change is achieved. \\
\promptspace{4}* **Alternative valid implementations are accepted (even if the changes differ significantly from Ground Truth).** \\
\promptspace{4}* Natural layout shifts caused by standard document flow are accepted. \\
\promptspace{4}* Minor deviations (e.g., slight color code differences, whitespace changes) are allowed. \\
\promptspace{4}* No new bugs or layout issues are introduced. \\

* **1 (Partial / Regression):** The instruction is partially reflected or caused issues. \\
\promptspace{4}* The change is attempted but is incomplete or slightly incorrect. \\
\promptspace{4}* OR, the change is correct, but it caused **unintended negative side effects**. \\
\promptspace{8}* *Examples of negative side effects:* Elements overlapping, unrelated sections becoming misaligned, layout collapse, or valid code being deleted. \\
\promptspace{8}* *Note:* **Do NOT penalize natural layout reflow** (e.g., content shifting down to make space) as a side effect. \\

* **0 (Failure):** The instruction is not reflected, or the code is broken. \\
\promptspace{4}* The code remains unchanged from the original (the Model Prediction Changes are empty). \\
\promptspace{4}* The resulting code would be syntactically invalid, corrupted, or unable to render. \\
\promptspace{4}* The modification is completely unrelated to the instruction. \\

\spverb|---| \\

\#\#\# 4. Output Format \\

Provide your evaluation in the following JSON format only: \\

\spverb|```json| \\
\{\{ \\
\promptspace{2}"reasoning": "Briefly explain your analysis here. Mention what changed, if it matches the ground truth, and if any side effects (vs natural reflow) occurred.", \\
\promptspace{2}"score": 0 \\
\}\} \\
\spverb|```| 
\end{promptbox}

The above is the prompt for the real-world subset. When applying it to the synthetic subset, we removed only the last note in Evaluation Step 2, which refers to the ground truth being taken from a real commit, and kept everything else identical.

\section{Inference Hyperparameters}
\label{sec:appendix_hyperparameters}

The sampling temperature was set to 1.0 and the random seed was fixed to 42 across the models where supported.
Additionally, the response format for all models was configured to JSON format.

Advanced internal reasoning or ``thinking'' features were explicitly enabled for each capable model to maximize their cognitive capacities. 
GPT-5 was configured with a high reasoning effort via the OpenAI API to optimize contextual processing for visual code editing. 
GPT-5.4 was likewise configured with a high reasoning effort.
Gemini 2.5 Pro was configured with a thinking token budget of 16,000 using the official Google GenAI SDK. 
Gemini 3.1 Pro was configured with the same thinking token budget of 16,000.
For Claude Sonnet 4, the adaptive thinking feature was enabled with a budget of 16,000 tokens within the AWS Bedrock runtime environment. 
For Claude Sonnet 5, adaptive thinking was enabled with the effort level set to high and a maximum output length of 20,000 tokens, within the same AWS Bedrock runtime environment.
Qwen3-VL-32B had its thinking pathways explicitly activated within the OpenAI-compatible server environment.

All other parameters were left at their default values based on the respective models' official libraries, SDKs, or runtime environments. 
GPT-5 and GPT-5.4 adhered to the standard OpenAI API default configurations. 
Gemini 2.5 Pro and Gemini 3.1 Pro followed the default sampling configurations of the official Google GenAI Python SDK. 
Claude Sonnet 4 and Claude Sonnet 5 adhered to the standard AWS Bedrock defaults for Anthropic Claude models, with deterministic reproduction handled implicitly by the infrastructure. 
Qwen3-VL-32B followed the default chat completion parameters defined by the local vLLM backend framework.

\input{figures/fig_client}
\section{Evaluation Tool}
\label{appendix:eval_tool}
As described in Section~\ref{sec:evaluation_metrics}, we conducted a human evaluation on a randomly sampled validation set. 
To facilitate this process, we developed and utilized the custom web-based annotation tool illustrated in Figure~\ref{fig:eval_tool}. 
This tool displays the rendered source code $\mathcal{R}(C_{src})$ and the rendered generated code $\mathcal{R}(C_{tgt})$ side-by-side. 
A ``Show the diff'' checkbox is positioned above the $\mathcal{R}(C_{tgt})$ rendering. 
When checked, the tool automatically detects the differences between $C_{src}$ and $C_{tgt}$, highlighting the modified UI elements with a red overlay, as demonstrated in the lower part of Figure~\ref{fig:eval_tool}. 
The bottom section of the interface provides radio buttons corresponding to our three-point evaluation scale, a free-text field for auxiliary notes, and navigation buttons to transition to other samples.

\begin{table*}[t]
    \centering
    \small
    \renewcommand{\arraystretch}{1.1} %
    \begin{tabular}{p{0.46\linewidth} | p{0.46\linewidth}}
        \toprule
        \textbf{GPT-5 Output} & \textbf{Qwen3-VL-32B Output} \\
        \midrule
        The handwritten note says ``same'' with arrows pointing across the three Top Stories cards (World, Tech, Business). It instructs that the ``Read'' call-to-action under each card should be consistent—aligned on the same horizontal baseline with uniform spacing and styling across all three columns.
        & The image shows a news website (NewsPulse) with no explicit "instructions" as a distinct set of steps for a task. However, the **"Get the Newsletter" section** contains a call-to-action with implicit instructions:  

- **To subscribe to the "Signals" weekly digest**:  
  1. Enter your email address in the input field (e.g., `you@example.com`).  
  2. Click the **"Subscribe"** button.  
  3. By doing so, you agree to the site’s Terms and Privacy Policy (as stated below the input field).  

No other parts of the image contain formal "instructions" (e.g., step-by-step guidance for a process). The rest of the content is standard news navigation, article previews, and site features (e.g., "Read Full Story," "Read" buttons for articles).  

If the question refers to *all* actionable elements, the core "instruction" is the newsletter subscription flow. If no other instructions exist beyond this, the answer is as above. \\
        \bottomrule
    \end{tabular}
    \caption{Qualitative comparison of the models' interpretations of the visual instructions. GPT-5 correctly focuses on the redline annotation, while Qwen3-VL-32B hallucinates instructions from the website's native content.}
    \label{tab:annotation_interpretation_example}
\end{table*}

\section{Details of the Cropping Experiment}
\label{appendix:crop_exp_for_claude}
To verify our hypothesis regarding the performance degradation of Claude Sonnet 4 caused by automatic image resizing, we conducted a follow-up evaluation using localized, cropped images in Section~\ref{sec:quantitative_evaluation}. 

Specifically, an automated script was used to detect the bounding box of the visual instructions $A_{vis}$ overlaid on the website screenshot $\operatorname{Overlay}(\mathcal{R}(C_{src}), A_{vis})$. 
We then added a 20-pixel safety margin to all sides to preserve the immediate visual context and cropped the screenshot into a rectangular image based on these expanded coordinates.

In this evaluation, we replaced the full-size website screenshot with the localized cropped image. 
All other experimental parameters, including the input source code $C_{src}$, the prompts, and the automated evaluation pipeline, remained strictly identical to the main experiment described in Section~\ref{sec:experiments}.

All models receive identical input images.
In the synthetic subset, the full screenshots are 1{,}280\,px wide with a long edge of 2{,}799--4{,}773\,px (median 4{,}141\,px), and the cropped images have a median long edge of 605\,px.
In the real-world subset, the long edge of the full screenshots ranges from 1{,}280 to 8{,}781\,px (median 1{,}376\,px), and the cropped images have a median long edge of 576\,px.
Any further resizing is performed on the API side and is neither exposed nor controllable, except for the documented limits of Claude Sonnet 4 and Claude Sonnet 5 discussed in Section~\ref{sec:quantitative_evaluation}.

\input{tables/tab_score_layered}
\section{Additional Experiment: Separation of Visual Instructions and Web Content}
\label{appendix:separation_of_instruction}

We hypothesized earlier in Section~\ref{sec:quantitative_evaluation} that the ability to appropriately distinguish and separate instructions from website content potentially influences performance.
To verify this point, we conducted an additional experiment examining whether explicitly separating visual instructions from the website content improves the models' performance.

Specifically, we input two images into the model simultaneously.
The first image is a screenshot of the Web UI with visual instructions overlaid on it, denoted as $\operatorname{Overlay}(\mathcal{R}(C_{src}),A_{vis})$, similar to the main experiment.
The second image extracts only the drawn instructions, denoted as $A_{vis}$, and makes the background transparent.
The two images have the same pixel dimensions, and each mark in the second image is placed at the same position as in the first, so that the marks can be matched to their locations on the page.
In the prompt, we instructed the model to use the second image as a reference to distinguish the instructions from the website content and modify the code.
The user prompt is shown below; the system prompt is the same as in the main experiment.
\begin{promptbox}[Layer-Separated Input: User Prompt]
You will be provided with the HTML and CSS code for a website. Additionally, you will be provided with two images: \\
1. The first image is a screenshot of the website with visual modification instructions overlaid on it. \\
2. The second image is a transparent overlay containing *only* the visual modification instructions. \\

Please use the second image as a reference to distinguish the visual instructions from the underlying website content in the first image. Do not confuse website text with instruction text. Follow the identified instructions and output the modified HTML and CSS. The output must be in JSON format. \\

\{html\_code\} \\
\{css\_code\}
\end{promptbox}

Table~\ref{tab:layered} shows the results of the additional experiment.
We evaluated the four models used in the initial validation.
GPT-5 and Claude Sonnet 4 improved their scores compared to the single image input~(Merged).
Specifically, the overall score of GPT-5 improved from 85.0 to 88.7, and Claude Sonnet 4 improved from 37.3 to 48.9.
The overall score of Qwen3-VL-32B showed little difference between the single-image input and the two-image input (64.0 vs. 64.1). 
However, for digital instructions, explicit layer separation yielded a significant performance boost from 60.0 to 68.6. 
This improvement indicates that the separation successfully facilitated the recognition of digital annotations. 
In contrast, the score for handwritten instructions decreased from 68.0 to 59.7. 
This decline suggests that isolating the layers conversely made it difficult for the model to identify the spatial positions of certain marks. 
Therefore, balancing information separation with spatial context preservation is another important consideration.

Additionally, the overall score of Gemini 2.5 Pro dropped significantly from 80.4 to 44.7.
A possible cause for this is a lack of capability in pixel-level or functional correspondence between multiple images.
The MMIU benchmark \citep{Meng:ICLR2025:mmiu} evaluates the performance of VLMs on multiple image input tasks, reporting that ``Visual Correspondence'' between images remains highly difficult for current VLMs. 
The authors reported that Gemini 1.5 Pro recorded scores significantly lower than other models in tasks such as ``Visual Correspondence'' and ``Functional Correspondence.''
Assuming that the model used in this study inherits these characteristics, it is likely that Gemini 2.5 Pro was unable to establish spatial correspondence between the two input images in our additional experiment, leading to a significant drop in accuracy.

\input{figures/fig_annotation_interpretation}
\section{Additional Experiment: Annotation Interpretation}
\label{appendix:annotation_interpretation}

As described in Section~\ref{sec:quantitative_evaluation}, we observed a performance drop in Qwen3-VL-32B when processing digital instructions compared to handwritten ones.
To investigate the cause of this discrepancy, we conducted an additional experiment.
To analyze how the models explicitly read and interpret the visual instructions in failure cases, we provided the annotated images to GPT-5 and Qwen3-VL-32B.
We then asked them to explicitly describe the instructions using the following prompt:

\begin{promptbox}[Annotation Interpretation]
Please explain the instructions written on the provided image. If you are unable to read them, please output \textquotesingle{}Unreadable\textquotesingle{}.
\end{promptbox}

The results revealed a difference in how the models process the visual hierarchy of the annotated images. 
GPT-5 demonstrated the ability to selectively focus on the overwritten instructions. 
In contrast, we observed that Qwen3-VL-32B tended to excessively read the irrelevant original content of the website itself.
Table~\ref{tab:annotation_interpretation_example} shows a representative example of the models' outputs for a specific case.
In this case, the intended visual instruction was a note indicating that a ``Read'' button should be implemented on the three ``Top Stories'' cards, as shown in Figure~\ref{fig:annotation_interpretation}.

\section{CDN Allowlist for Rendering the Real-World Subset}
\label{appendix:cdn_allowlist}
When rendering the real-world subset (Section~\ref{sec:real_world}), we allowed external requests only to the following hosts and their subdomains: \texttt{fonts.googleapis.com}, \texttt{fonts.gstatic.com}, and \texttt{ajax.googleapis.com} (Google Fonts and APIs); \texttt{cdn.jsdelivr.net} (jsDelivr); \texttt{cdnjs.cloudflare.com} (cdnjs); \texttt{unpkg.com} (unpkg); \texttt{stackpath.bootstrapcdn.com} and \texttt{maxcdn.bootstrapcdn.com} (BootstrapCDN); and \texttt{code.jquery.com} (jQuery CDN).

\section{Details of Edit Application on the Real-World Subset}
\label{appendix:real_world}
As described in Section~\ref{sec:real_world}, the models output their edits in the search-and-replace format for the real-world subset, and each edit is applied by locating the string to be replaced in the target file.
If the string to be replaced is not found in the file, the edit is not applied; if it occurs more than once, we replace its first occurrence.

Multiple matches were rare: 34 of the 1,127 predicted edits across the seven models (3.0\%; 0.6--8.0\% per model).
In contrast, the proportion of instances in which no edit could be applied, and which therefore scored 0, was 0.0--2.5\% for the GPT and Gemini models, 1.6\% for Claude Sonnet 5, 9.8\% for Claude Sonnet 4, and 39.3\% for Qwen3-VL-32B.
This indicates that compliance with the edit format, apart from editing capability, can affect the scores.

\input{tables/tab_dataset_stats}
\section{Dataset Statistics}
\label{appendix:dataset_stats}
This section reports detailed statistics of the synthetic benchmark (175 cases), summarized in Table~\ref{tab:dataset_stats}.
The 175 synthetic cases are built on nine base websites (three website types $\times$ three CSS frameworks), each shared by 18--20 cases.
Of the 81 cases containing an arrow, 29 also contain a rough UI sketch.
This is the arrow-plus-sketch configuration linked to the lowest scores in Section~\ref{sec:case_analysis}.
The table also reports the size of each cell used in the attribute-wise analysis in Section~\ref{sec:quantitative_evaluation}.

\section{Distribution of Evaluation Outcomes}
\label{appendix:outcome_rates}
\input{tables/tab_outcome_rates}
Table~\ref{tab:outcome_rates} reports the proportions of Success, Partial Success, and Failure.

\section{Per-cell Confidence Intervals}
\label{appendix:marginal_ci}
\input{tables/tab_marginal_ci}

This section provides, in Table~\ref{tab:marginal_ci}, the 3-judge-median scores and case-level cluster bootstrap 95\% confidence intervals ($B{=}10{,}000$) for every cell of Tables~\ref{tab:results_modality}, \ref{tab:results_css_framework}, \ref{tab:results_category}, \ref{tab:results_site_type}, and~\ref{tab:results_real}.

\end{document}

%% file: figures/fig_overview.tex
\begin{figure}[t]
  \centering
  \includegraphics[width=0.9\linewidth]{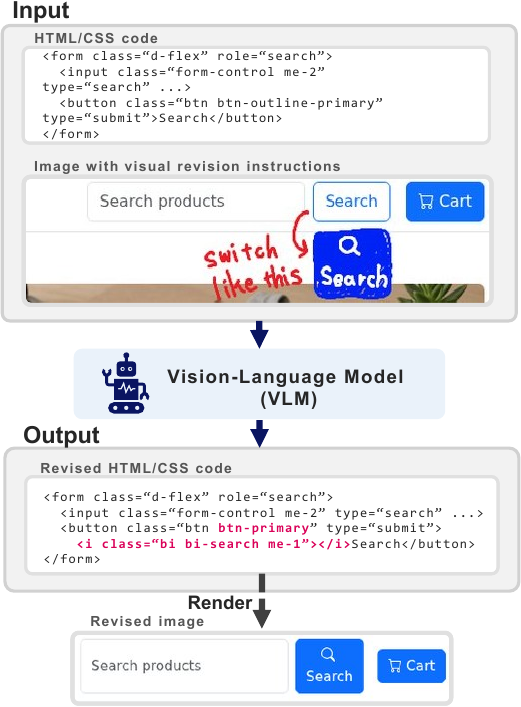}
  \caption{Task overview. The VLM takes an image with visual revision instructions and the corresponding HTML/CSS code as input, and outputs the revised code.}
  \label{fig:overview}
\end{figure}

%% file: tables/tab_results_modality.tex
\begin{table}[t]
    \centering
    \small
    \tabcolsep 7pt
    \renewcommand{\arraystretch}{1.2}
    \begin{tabular}{lccc}
    \toprule
    Model & All & Handwritten & Digital \\ \midrule
    GPT-5 & 85.0 & 82.0 & 88.0 \\
    GPT-5.4 & 82.6 & 80.0 & 85.1 \\
    Claude Sonnet 4 & 37.3 & 30.0 & 44.6 \\
    Claude Sonnet 5 & 83.9 & 85.4 & 82.3 \\
    Gemini 2.5 Pro & 80.4 & 80.0 & 80.9 \\
    Gemini 3.1 Pro & \textbf{89.0} & \textbf{90.0} & \textbf{88.0} \\
    Qwen3-VL-32B & 64.0 & 68.0 & 60.0 \\ \bottomrule
    \end{tabular}
    \caption{Average evaluation scores on the entire dataset and categorized by visual instruction style (handwritten versus digital instructions). 
    }
    \label{tab:results_modality}
\end{table}

%% file: figures/fig_examples.tex
\newcommand{\paddedimg}[1]{%
    \begin{minipage}[c]{\linewidth}
        \centering %
        \vspace{0.5em} %
        \includegraphics[width=0.95\linewidth]{#1}
        \vspace{0.5em} %
    \end{minipage}%
}

\begin{figure*}[t]
  \centering
  \small
  
  \begin{tabular}{m{4em}m{0.26\textwidth}m{0.26\textwidth}m{0.26\textwidth}}
    \toprule
     & \centering (a) & \centering (b) & \centering (c) \tabularnewline
    \midrule
    
    \parbox[c][8em][c]{3em}{\centering Image\\instruction} &
    \paddedimg{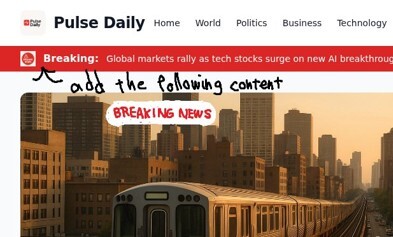} & 
    \paddedimg{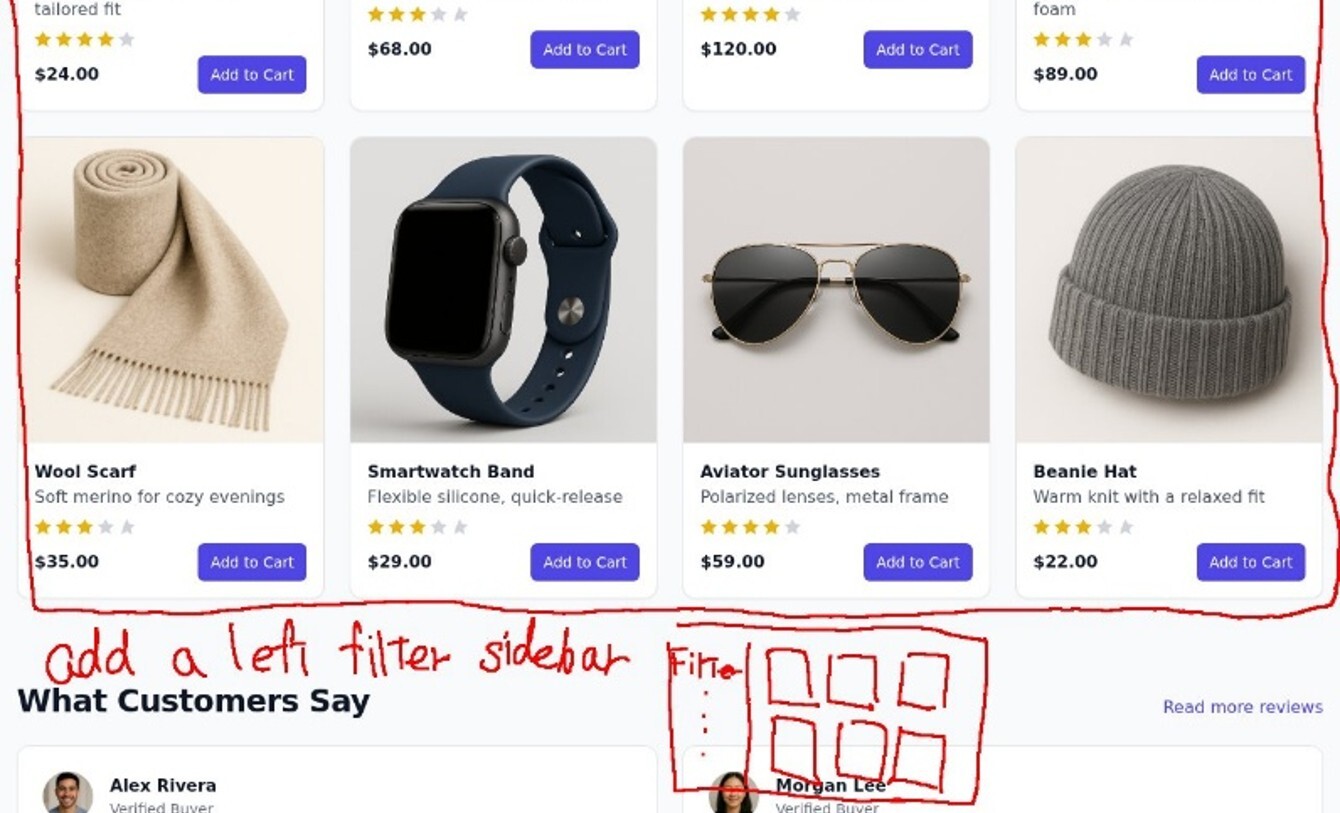} & 
    \paddedimg{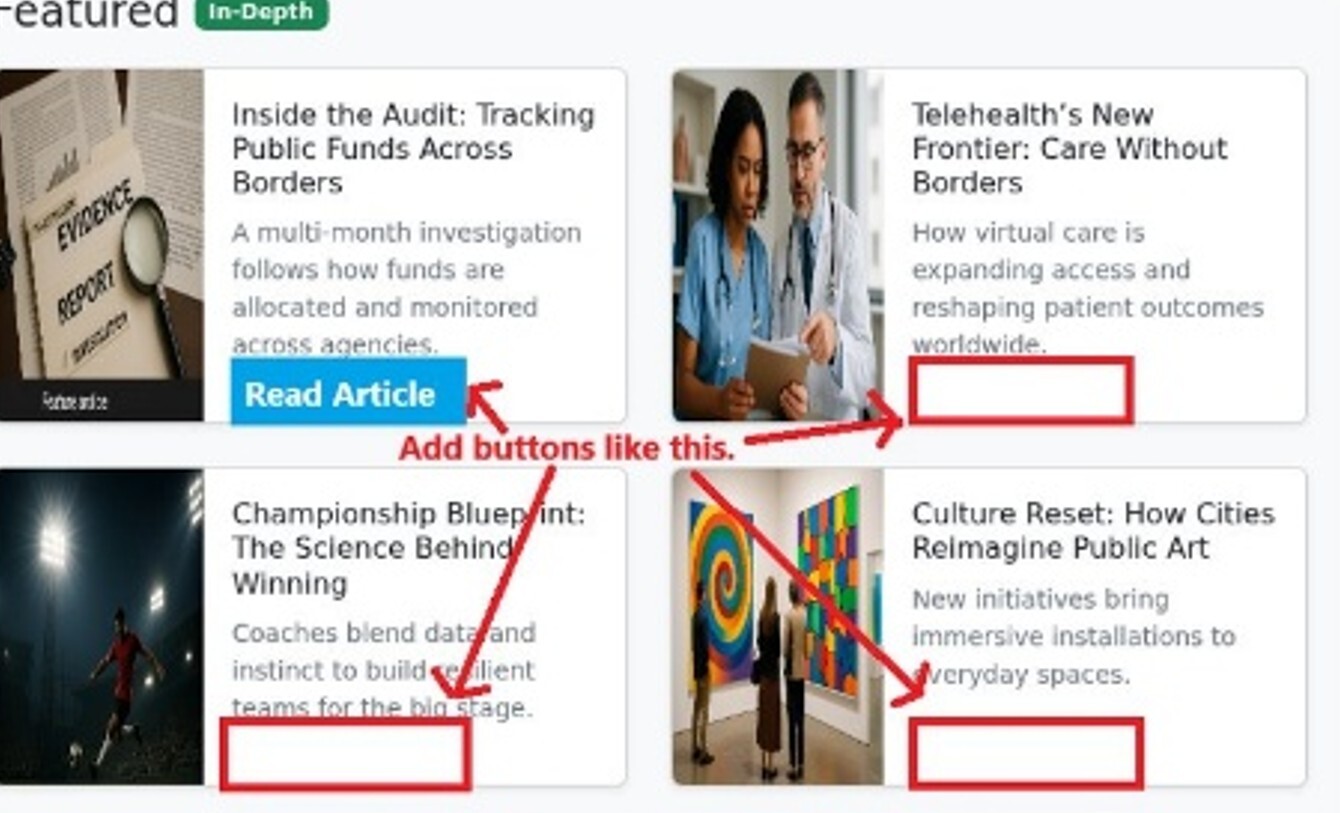} \tabularnewline
    \midrule
    
    \parbox[c][8em][c]{3em}{\centering Modified} &
    \paddedimg{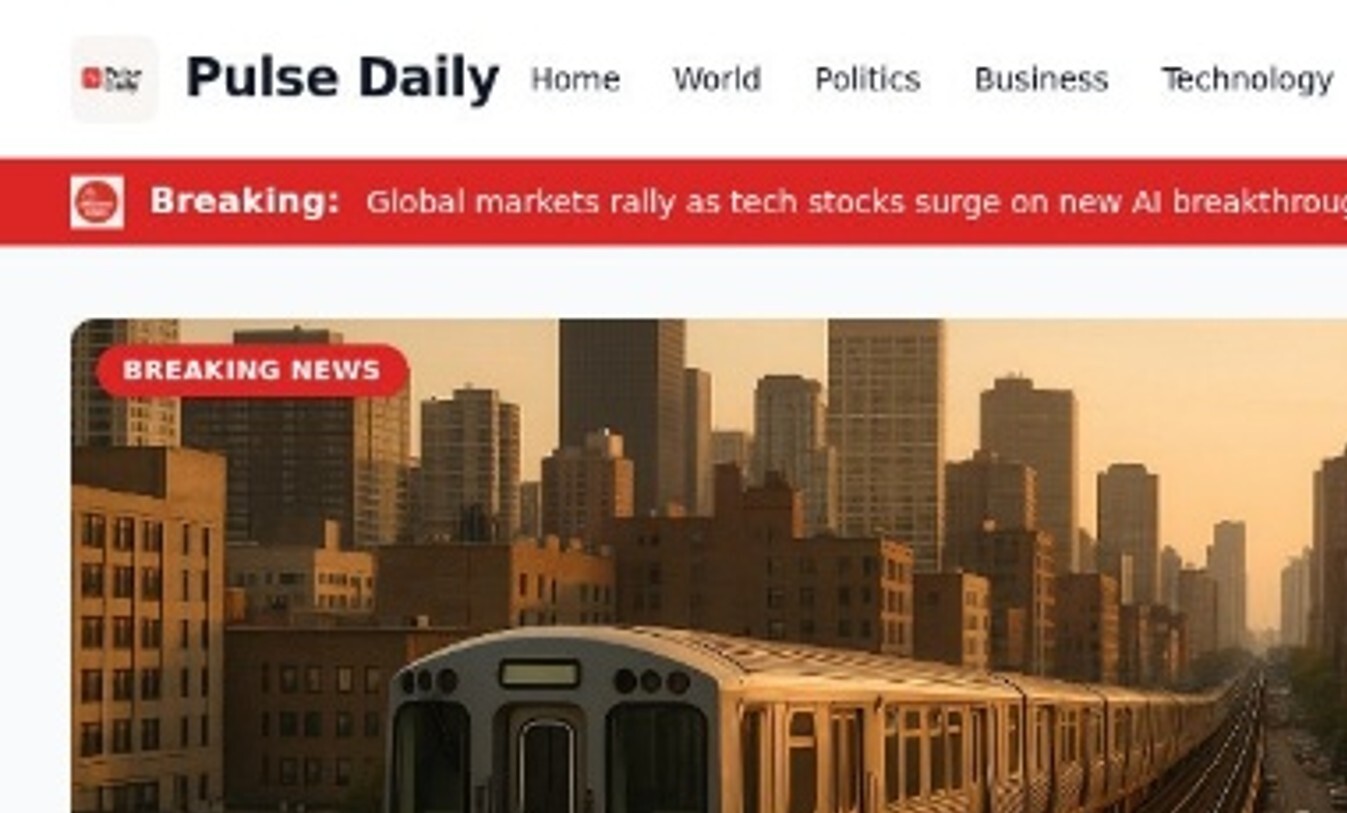} & 
    \paddedimg{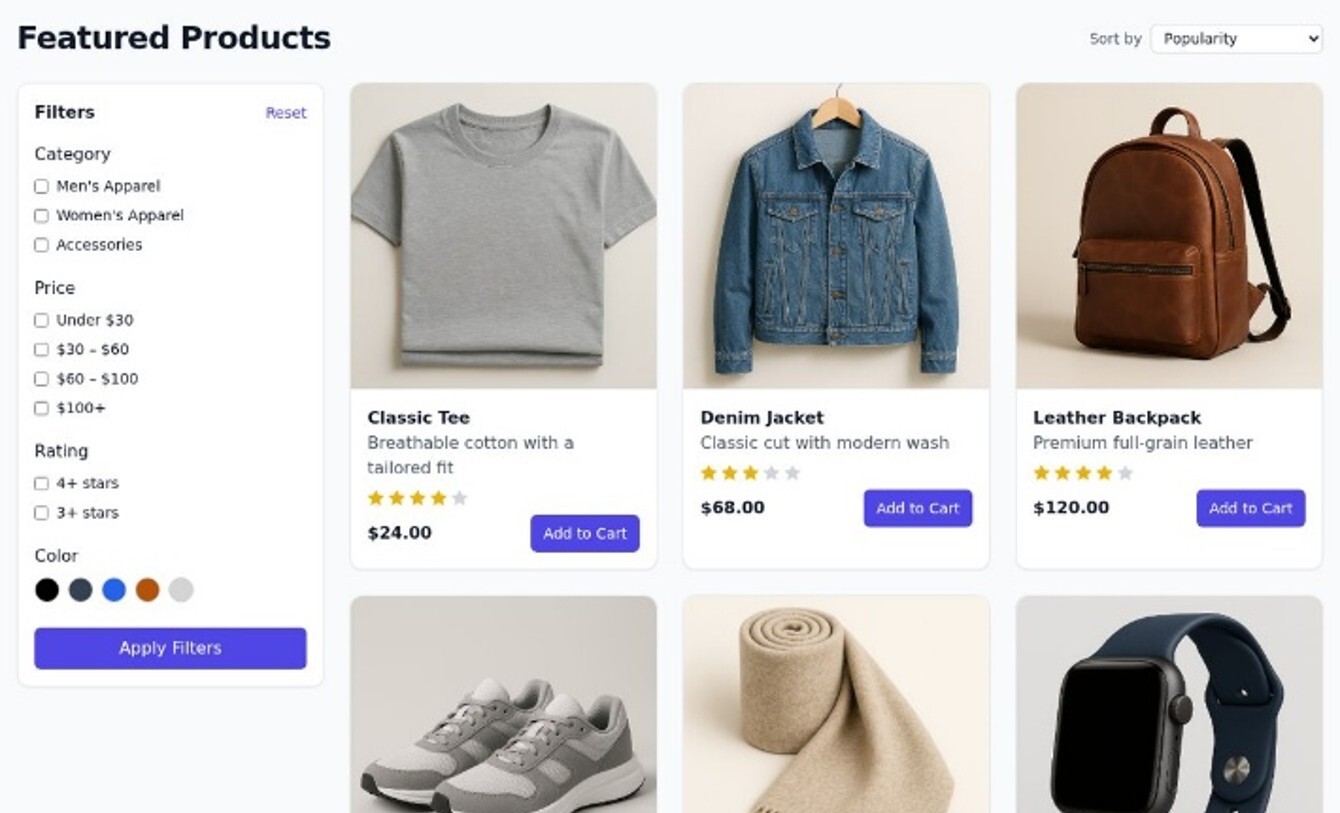} & 
    \paddedimg{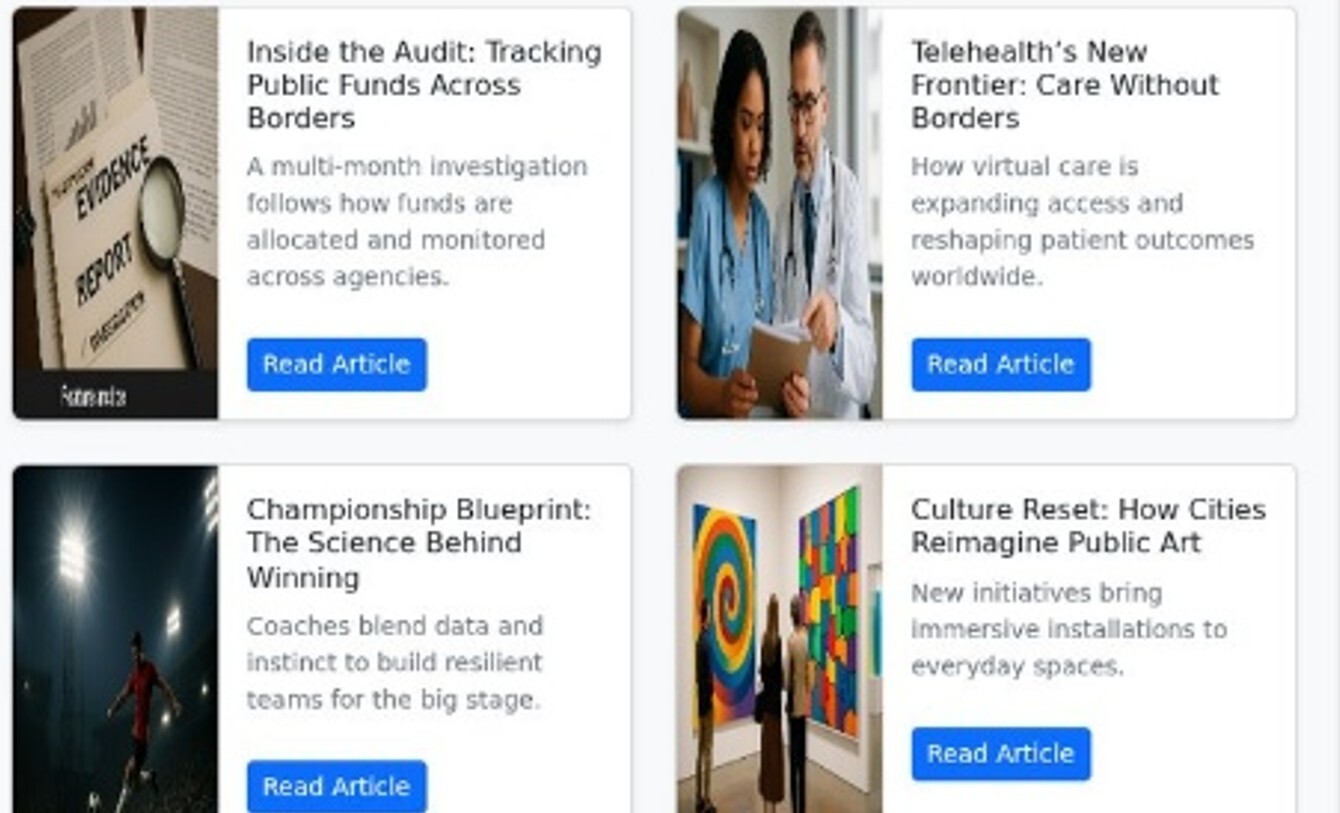} \tabularnewline
    \bottomrule
  \end{tabular}
  \caption{Case analysis: (a) A failure case where a rough shape of additional UI is drawn away from the revision position and connected by an arrow. (b) A success case where the rough shape is drawn directly adjacent to the revision position indicated by text. (c) A success case where the revision area is explicitly designated by an enclosure.}%
  \label{fig:examples}
\end{figure*}

%% file: tables/tab_full_crop.tex
\begin{table}[t]
    \centering
    \small
    \tabcolsep 7pt
    \renewcommand{\arraystretch}{1.2}
\begin{tabular}{lccc}
    \toprule
    Model & Full & Crop & $\Delta$ (crop$-$full) \\ \midrule
    GPT-5 & 85.0 & 89.4 & $+4.4$ \\
    GPT-5.4 & 82.6 & 89.7 & $+7.1$ \\
    Claude Sonnet 4 & 37.3 & 64.3 & $\mathbf{+27.0}$ \\
    Claude Sonnet 5 & 83.9 & 86.0 & $+2.1$ \\
    Gemini 2.5 Pro & 80.4 & 84.1 & $+3.7$ \\
    Gemini 3.1 Pro & 89.0 & 90.6 & $+1.6$ \\
    Qwen3-VL-32B & 64.0 & 66.1 & $+2.1$ \\ \bottomrule
    \end{tabular}
    \caption{Full-image versus cropped-image scores for all evaluated models.}
    \label{tab:full_crop}
\end{table}

%% file: tables/tab_results_css_framework.tex
\begin{table}[t]
    \centering
    \small
    \tabcolsep 5pt
    \renewcommand{\arraystretch}{1.1}
    \begin{tabular}{lccc}
    \toprule
    Model & Vanilla & Bootstrap & Tailwind \\ \midrule
    GPT-5 & 91.7 & 77.2 & 85.8 \\
    GPT-5.4 & 87.5 & 75.4 & 84.5 \\
    Claude Sonnet 4 & 44.6 & 30.3 & 36.6 \\
    Claude Sonnet 5 & 84.6 & 81.1 & 85.8 \\
    Gemini 2.5 Pro & 82.9 & 75.9 & 82.3 \\
    Gemini 3.1 Pro & 89.2 & 87.7 & 90.1 \\
    Qwen3-VL-32B & 66.2 & 60.1 & 65.5 \\ \bottomrule
    \end{tabular}
    \caption{Average evaluation scores categorized by CSS framework.}
    \label{tab:results_css_framework}
\end{table}

%% file: tables/tab_results_category.tex
\begin{table}[t]
    \centering
    \small
    \tabcolsep 7pt
    \renewcommand{\arraystretch}{1.1}
    \begin{tabular}{lccccc}
    \toprule
    Model & LA & CO & TR & UB & LE \\ \midrule
    GPT-5 & 76.6 & 84.3 & 91.0 & 81.9 & 90.3 \\
    GPT-5.4 & 75.8 & 87.1 & 90.3 & 77.8 & 81.2 \\
    Claude Sonnet 4 & 32.8 & 32.1 & 45.8 & 36.1 & 38.9 \\
    Claude Sonnet 5 & 71.9 & 87.9 & 93.8 & 81.9 & 82.6 \\
    Gemini 2.5 Pro & 79.7 & 81.4 & 88.2 & 74.3 & 78.5 \\
    Gemini 3.1 Pro & 76.6 & 94.3 & 97.2 & 88.2 & 87.5 \\
    Qwen3-VL-32B & 46.9 & 67.9 & 81.9 & 63.9 & 57.6 \\ \bottomrule
    \end{tabular}
    \caption{Average evaluation scores categorized by the five revision proposal categories. (LA: Layout, CO: Color, TR: Text Readability, UB: Usability of Buttons, LE: Learnability).}
    \label{tab:results_category}
\end{table}

%% file: tables/tab_results_site_type.tex
\begin{table}[t]
    \centering
    \small
    \tabcolsep 7pt
    \renewcommand{\arraystretch}{1.1}
    \begin{tabular}{lccc}
    \toprule
    Model & Portfolio & Store & News \\ \midrule
    GPT-5 & 88.1 & 84.3 & 82.5 \\
    GPT-5.4 & 86.9 & 85.6 & 75.0 \\
    Claude Sonnet 4 & 40.3 & 41.1 & 30.3 \\
    Claude Sonnet 5 & 83.9 & 86.0 & 81.6 \\
    Gemini 2.5 Pro & 86.4 & 79.7 & 75.0 \\
    Gemini 3.1 Pro & 86.4 & 93.2 & 87.3 \\
    Qwen3-VL-32B & 69.5 & 64.8 & 57.5 \\ \bottomrule
    \end{tabular}
    \caption{Average evaluation scores categorized by the three types of base websites.}
    \label{tab:results_site_type}
\end{table}

%% file: figures/fig_news_bootstrap.tex
\begin{figure}[t]
  \centering
  \includegraphics[width=0.9\linewidth]{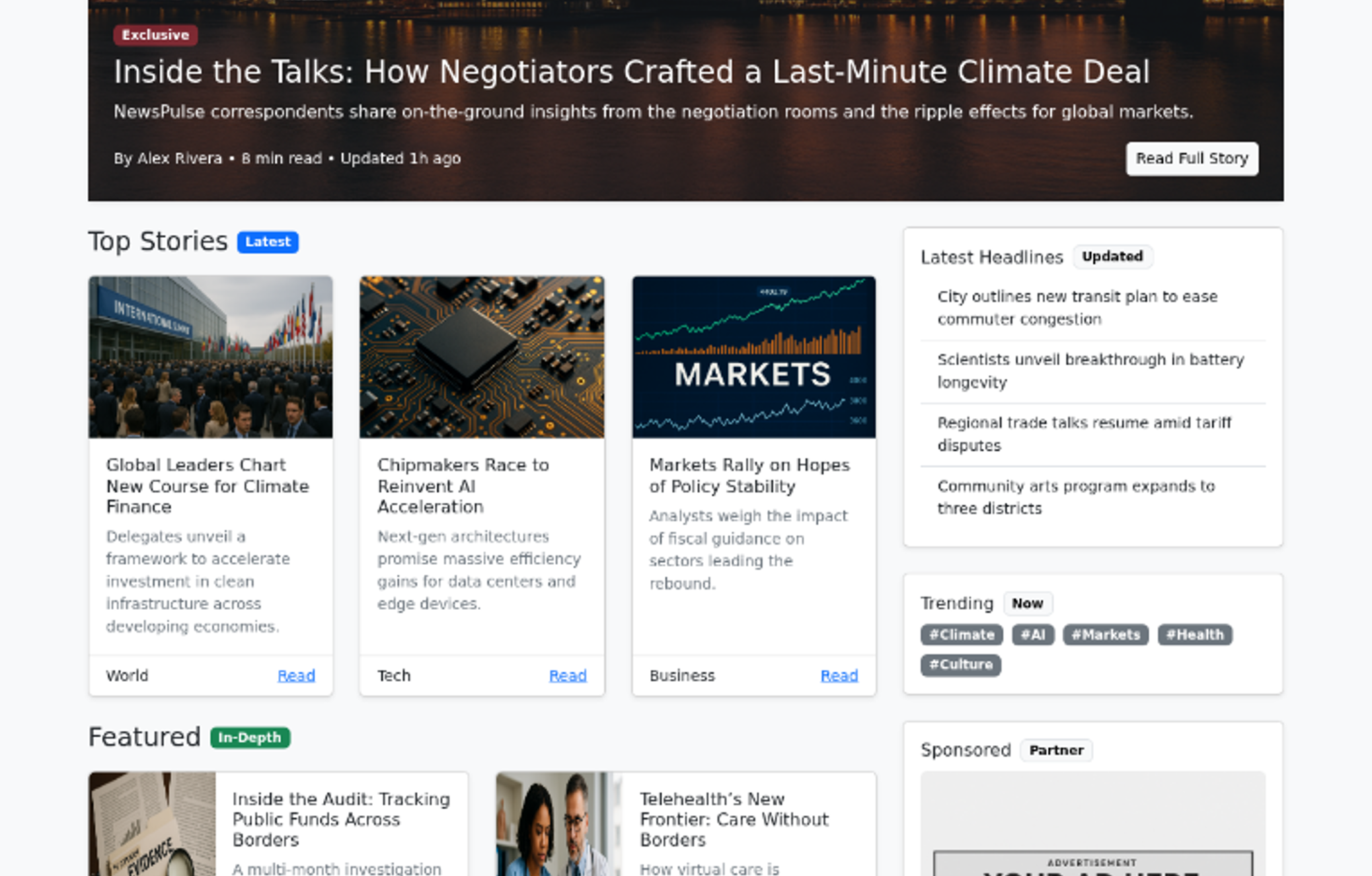}
  \caption{A news website generated using the Bootstrap CSS framework. This type of website contains complex structures such as asymmetrical grid layouts with sidebars and deep nesting structures.}
  \label{fig:news_bootstrap}
\end{figure}

%% file: tables/tab_score_elements.tex
\begin{table}[t]
    \centering
    \small
    \tabcolsep 3pt
    \renewcommand{\arraystretch}{1.1}
    \begin{tabular}{lccc}
    \toprule
    Drawing Element & Present & Absent & $\Delta$ \\ \midrule
    Arrow & \textcolor{darkred}{70.5}\,{\scriptsize(81)} & 78.1\,{\scriptsize(94)} & $-7.6^{*}$ \\
    Enclosure & \textcolor{darkgreen}{80.0}\,{\scriptsize(116)} & 64.0\,{\scriptsize(59)} & $+15.9^{*}$ \\
    Rough Shape of Additional UI & \textcolor{darkred}{67.2}\,{\scriptsize(41)} & 76.9\,{\scriptsize(134)} & $-9.7^{*}$ \\ \bottomrule \end{tabular}
    \caption{Average evaluation scores (pooled over all seven models) categorized by the presence or absence of specific drawing elements in the visual instructions. $\Delta$ is Present$-$Absent; $p$ values are from a two-sided case-level cluster bootstrap ($B{=}10{,}000$). $^{*}$~$p{<}0.05$ after Benjamini--Hochberg FDR correction within this family of three tests. Numbers in parentheses are the numbers of cases in each cell (out of 175; each case yields two instances per model).}
    \label{tab:score_elements}
\end{table}

%% file: tables/tab_score_arrow_shape.tex
\begin{table}[t]
    \centering
    \small
    \tabcolsep 5pt
    \renewcommand{\arraystretch}{1.1}
    \begin{tabular}{@{}lcc@{}}
    \toprule & w/ Rough Shape & w/o Rough Shape \\ \midrule
    w/ Arrow & \textcolor{darkred}{61.2}\,{\scriptsize(29)} & 75.7\,{\scriptsize(52)} \\
    w/o Arrow & 81.5\,{\scriptsize(12)} & 77.6\,{\scriptsize(82)} \\ \bottomrule
    \end{tabular}
    \caption{Detailed average evaluation scores (pooled over all seven models) analyzing the co-occurrence of arrows and rough shapes of additional UI within the visual instructions. Numbers in parentheses are the numbers of cases in each cell.}
    \label{tab:score_arrow_shape}
\end{table}

%% file: tables/tab_results_real.tex
\begin{table}[t]
    \centering
    \small
    \tabcolsep 5pt
    \renewcommand{\arraystretch}{1.2}
    \begin{tabular}{lcccc}
    \toprule
    & \multicolumn{2}{c}{Synthetic} & \multicolumn{2}{c}{Real} \\
    \cmidrule(lr){2-3} \cmidrule(lr){4-5}
    Model & Full & Crop & Full & Crop \\ \midrule
    GPT-5 & 77.6 & 86.9 & 81.6 & 79.9 \\
    GPT-5.4 & 86.0 & 88.1 & 84.8 & \textbf{88.5} \\
    Claude Sonnet 4 & 34.0 & 65.1 & 57.8 & 61.5 \\
    Claude Sonnet 5 & 80.7 & 79.4 & 77.0 & 70.5 \\
    Gemini 2.5 Pro & 80.9 & 83.6 & 79.1 & 77.5 \\
    Gemini 3.1 Pro & \textbf{87.7} & \textbf{89.6} & \textbf{89.3} & 88.1 \\
    Qwen3-VL-32B & 50.3 & 55.7 & 41.8 & 39.3 \\ \bottomrule
    \end{tabular}
    \caption{Results on the real-world website subset compared with the synthetic subset, under full-image and cropped-image input. For comparability, the Synthetic columns report scores obtained by re-running both inference and evaluation under the same edit-replacement output format used for the real websites.}
    \label{tab:results_real}
\end{table}

%% file: figures/fig_client.tex
\begin{figure*}[t]
  \centering
  \includegraphics[width=1.0\linewidth]{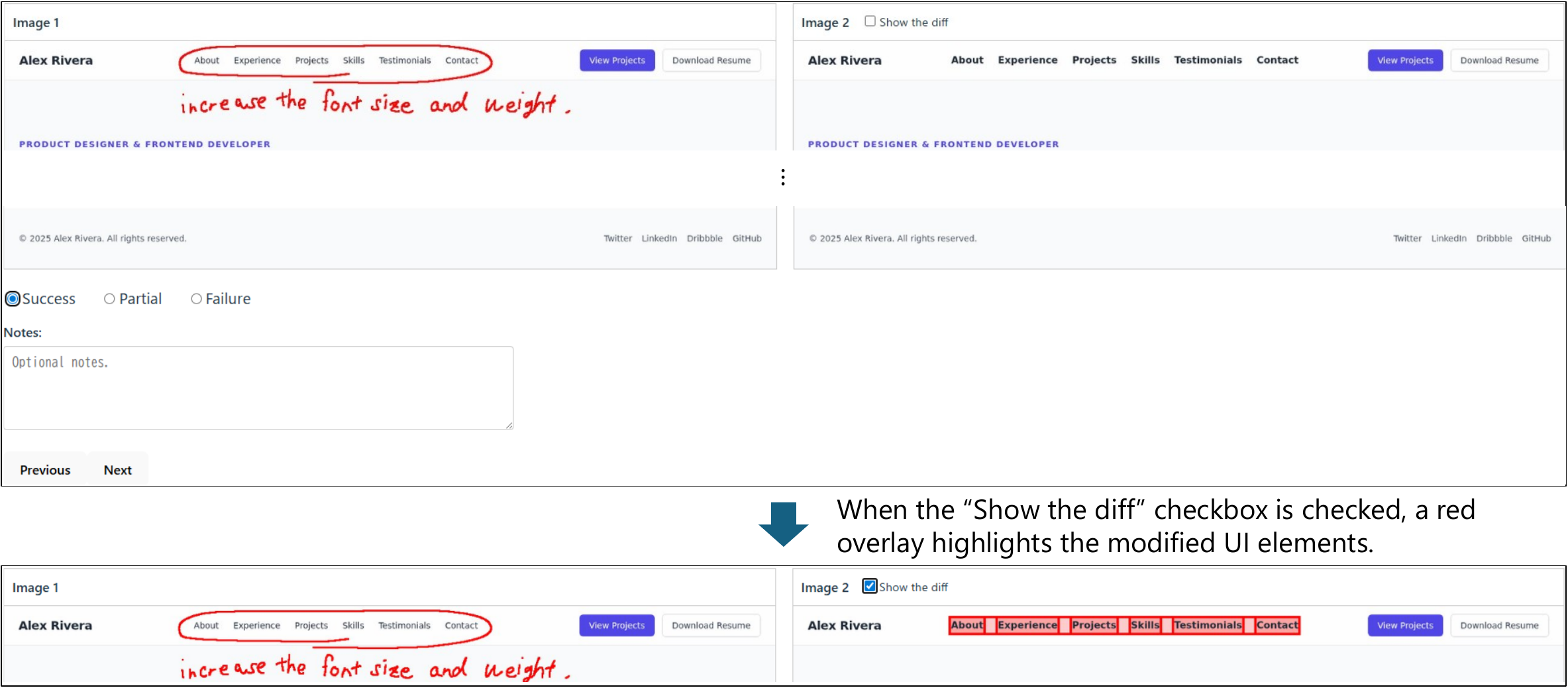}
  \caption{Our custom annotation tool for human validation. It displays the rendered base website (``Image 1'') and the model prediction (``Image 2'') side-by-side. Evaluators can utilize the ``Show the diff'' feature to overlay red highlights on modified elements, facilitating accurate assessment. Input fields for scores and notes are provided at the bottom.}
  \label{fig:eval_tool}
\end{figure*}

%% file: tables/tab_score_layered.tex
\begin{table*}[t]
  \centering
  \small
  \tabcolsep 5pt
  \renewcommand{\arraystretch}{1.1}
  \begin{tabular}{lcccccc}
    \toprule
    & \multicolumn{2}{c}{All} & \multicolumn{2}{c}{Handwritten} & \multicolumn{2}{c}{Digital} \\
    \cmidrule(lr){2-3} \cmidrule(lr){4-5} \cmidrule(lr){6-7}
    Model & Merged & Separated & Merged & Separated & Merged & Separated \\
    \midrule
    GPT-5 & 85.0 & 88.7 & 82.0 & 87.4 & 88.0 & 90.0 \\
    Claude Sonnet 4 & 37.3 & 48.9 & 30.0 & 45.7 & 44.6 & 52.0 \\
    Gemini 2.5 Pro & 80.4 & 44.7 & 80.0 & 42.6 & 80.9 & 46.9 \\
    Qwen3-VL-32B & 64.0 & 64.1 & 68.0 & 59.7 & 60.0 & 68.6 \\
    \bottomrule
  \end{tabular}
  \caption{Evaluation results of the additional layer-separation experiment, on the same 3-judge median as the main tables. ``Merged'' indicates the single image input (identical to the main experiment), and ``Separated'' indicates the two-image input (original UI and transparent instruction layer). The separated-layer outputs are scored by all three judges (GPT-5, Gemini 2.5 Pro, and Claude Sonnet 4), and predictions that failed to render are scored $0$.}
  \label{tab:layered}
\end{table*}

%% file: figures/fig_annotation_interpretation.tex
\begin{figure}[t]
  \centering
  \includegraphics[width=1.0\linewidth]{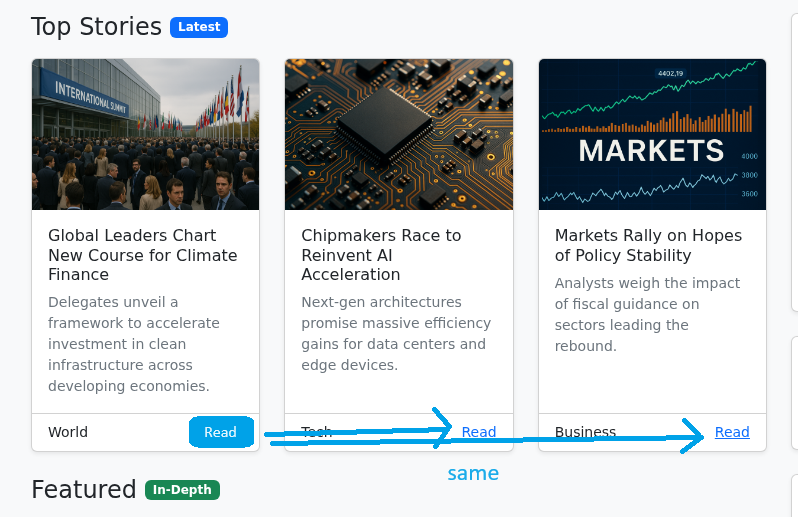}
  \caption{An example of visual instructions for the annotation interpretation analysis.}
  \label{fig:annotation_interpretation}
\end{figure}

%% file: tables/tab_dataset_stats.tex
\begin{table}[t]
    \centering
    \small
    \tabcolsep 5pt
    \renewcommand{\arraystretch}{1.1}
    \begin{tabular}{lrr}
    \toprule
    & $n$ & \% \\ \midrule
    \multicolumn{3}{l}{\textbf{Drawing elements (per 175 cases)}} \\
    Enclosure & 116 & 66.3 \\
    Arrow & 81 & 46.3 \\
    Rough UI sketch & 41 & 23.4 \\
    \quad Arrow $\land$ rough UI sketch & 29 & 16.6 \\ \midrule
    \multicolumn{3}{l}{\textbf{Number of elements per case}} \\
    0 elements & 16 & 9.1 \\
    1 element & 96 & 54.9 \\
    2 elements & 47 & 26.9 \\
    3 elements & 16 & 9.1 \\ \midrule
    \multicolumn{3}{l}{\textbf{Website type (instances per model)}} \\
    Portfolio & 118 & 33.7 \\
    Store & 118 & 33.7 \\
    News & 114 & 32.6 \\ \midrule
    \multicolumn{3}{l}{\textbf{CSS framework (instances per model)}} \\
    Vanilla & 120 & 34.3 \\
    Bootstrap & 114 & 32.6 \\
    Tailwind & 116 & 33.1 \\ \midrule
    \multicolumn{3}{l}{\textbf{Revision category (instances per model)}} \\
    Layout (LA) & 64 & 18.3 \\
    Color (CO) & 70 & 20.0 \\
    Text Readability (TR) & 72 & 20.6 \\
    Usability of Buttons (UB) & 72 & 20.6 \\
    Learnability (LE) & 72 & 20.6 \\ \bottomrule
    \end{tabular}
    \caption{Statistics of the visual instructions in the synthetic benchmark (175 cases; 350 instances per model over the two annotation styles).}
    \label{tab:dataset_stats}
\end{table}

%% file: tables/tab_outcome_rates.tex
\begin{table}[!t]
    \centering
    \small
    \tabcolsep 4pt
    \renewcommand{\arraystretch}{1.1}
    \begin{tabular}{lcccccc}
    \toprule
    & \multicolumn{3}{c}{Synthetic} & \multicolumn{3}{c}{Real} \\
    \cmidrule(lr){2-4} \cmidrule(lr){5-7}
    Model & S & P & F & S & P & F \\ \midrule
    GPT-5 & 76.9 & 16.3 & 6.9 & 74.6 & 13.9 & 11.5 \\
    GPT-5.4 & 75.4 & 14.3 & 10.3 & 78.7 & 12.3 & 9.0 \\
    Claude Sonnet 4 & 30.9 & 12.9 & 56.3 & 50.8 & 13.9 & 35.2 \\
    Claude Sonnet 5 & 77.1 & 13.4 & 9.4 & 71.3 & 11.5 & 17.2 \\
    Gemini 2.5 Pro & 69.7 & 21.4 & 8.9 & 68.0 & 22.1 & 9.8 \\
    Gemini 3.1 Pro & 83.7 & 10.6 & 5.7 & 83.6 & 11.5 & 4.9 \\
    Qwen3-VL-32B & 54.0 & 20.0 & 26.0 & 36.9 & 9.8 & 53.3 \\ \bottomrule
    \end{tabular}
    \caption{Proportions (\%) of Success (S), Partial Success (P), and Failure (F) under the 3-judge median, with full-image input. Synthetic corresponds to the main setting of Table~\ref{tab:results_modality} (350 instances per model), and Real to the Full column of Table~\ref{tab:results_real} (122 instances per model).}
    \label{tab:outcome_rates}
\end{table}

%% file: tables/tab_marginal_ci.tex
\begin{table*}[t]
    \centering
    \small
    \tabcolsep 4pt

    \begin{tabular}{lccc}
    \toprule
    \multicolumn{4}{c}{\textbf{Entire Dataset and Instruction Style}} \\
    Model & All & Handwritten & Digital \\ \midrule
    GPT-5 & 85.0\,{\scriptsize[81.4, 88.4]} & 82.0\,{\scriptsize[77.1, 86.6]} & 88.0\,{\scriptsize[83.7, 91.7]} \\
    GPT-5.4 & 82.6\,{\scriptsize[78.3, 86.7]} & 80.0\,{\scriptsize[74.6, 85.1]} & 85.1\,{\scriptsize[80.6, 89.4]} \\
    Claude Sonnet 4 & 37.3\,{\scriptsize[31.4, 43.1]} & 30.0\,{\scriptsize[23.7, 36.6]} & 44.6\,{\scriptsize[37.7, 51.4]} \\
    Claude Sonnet 5 & 83.9\,{\scriptsize[79.7, 87.7]} & 85.4\,{\scriptsize[80.9, 89.7]} & 82.3\,{\scriptsize[77.4, 86.9]} \\
    Gemini 2.5 Pro & 80.4\,{\scriptsize[76.4, 84.3]} & 80.0\,{\scriptsize[74.9, 84.9]} & 80.9\,{\scriptsize[76.3, 85.1]} \\
    Gemini 3.1 Pro & \textbf{89.0}\,{\scriptsize[85.4, 92.4]} & \textbf{90.0}\,{\scriptsize[86.3, 93.4]} & \textbf{88.0}\,{\scriptsize[83.7, 92.0]} \\
    Qwen3-VL-32B & 64.0\,{\scriptsize[58.7, 69.1]} & 68.0\,{\scriptsize[61.7, 74.0]} & 60.0\,{\scriptsize[53.4, 66.3]} \\
    \bottomrule
    \end{tabular}

    \vspace{0.8em}

    \begin{tabular}{lccc}
    \toprule
    \multicolumn{4}{c}{\textbf{Website Type}} \\
    Model & Portfolio & Store & News \\ \midrule
    GPT-5 & 88.1 {\scriptsize[81.8, 93.6]} & 84.3 {\scriptsize[78.4, 89.8]} & 82.5 {\scriptsize[75.9, 88.6]} \\
    GPT-5.4 & 86.9 {\scriptsize[79.7, 93.2]} & 85.6 {\scriptsize[78.4, 91.9]} & 75.0 {\scriptsize[65.8, 83.3]} \\
    Claude Sonnet 4 & 40.3 {\scriptsize[31.4, 49.6]} & 41.1 {\scriptsize[30.5, 51.7]} & 30.3 {\scriptsize[20.2, 40.8]} \\
    Claude Sonnet 5 & 83.9 {\scriptsize[76.3, 90.3]} & 86.0 {\scriptsize[79.2, 91.9]} & 81.6 {\scriptsize[74.1, 88.6]} \\
    Gemini 2.5 Pro & 86.4 {\scriptsize[80.5, 91.9]} & 79.7 {\scriptsize[72.0, 86.4]} & 75.0 {\scriptsize[68.0, 82.0]} \\
    Gemini 3.1 Pro & 86.4 {\scriptsize[79.7, 92.8]} & 93.2 {\scriptsize[88.1, 97.5]} & 87.3 {\scriptsize[80.3, 93.4]} \\
    Qwen3-VL-32B & 69.5 {\scriptsize[59.7, 78.4]} & 64.8 {\scriptsize[55.5, 73.7]} & 57.5 {\scriptsize[49.1, 65.8]} \\
    \bottomrule
    \end{tabular}

    \vspace{0.8em}

    \begin{tabular}{lccc}
    \toprule
    \multicolumn{4}{c}{\textbf{CSS Framework}} \\
    Model & Vanilla & Bootstrap & Tailwind \\ \midrule
    GPT-5 & 91.7 {\scriptsize[87.9, 95.0]} & 77.2 {\scriptsize[69.7, 84.2]} & 85.8 {\scriptsize[79.3, 91.8]} \\
    GPT-5.4 & 87.5 {\scriptsize[80.8, 93.3]} & 75.4 {\scriptsize[67.1, 83.3]} & 84.5 {\scriptsize[76.3, 91.4]} \\
    Claude Sonnet 4 & 44.6 {\scriptsize[34.6, 54.6]} & 30.3 {\scriptsize[21.1, 39.5]} & 36.6 {\scriptsize[26.7, 47.0]} \\
    Claude Sonnet 5 & 84.6 {\scriptsize[77.5, 90.8]} & 81.1 {\scriptsize[74.1, 87.7]} & 85.8 {\scriptsize[78.0, 92.7]} \\
    Gemini 2.5 Pro & 82.9 {\scriptsize[76.2, 89.2]} & 75.9 {\scriptsize[68.9, 82.5]} & 82.3 {\scriptsize[75.0, 88.4]} \\
    Gemini 3.1 Pro & 89.2 {\scriptsize[82.5, 95.0]} & 87.7 {\scriptsize[81.1, 93.4]} & 90.1 {\scriptsize[84.1, 95.3]} \\
    Qwen3-VL-32B & 66.2 {\scriptsize[57.9, 74.6]} & 60.1 {\scriptsize[50.0, 69.7]} & 65.5 {\scriptsize[56.5, 75.0]} \\
    \bottomrule
    \end{tabular}

    \vspace{0.8em}

    \begin{tabular}{lcccc}
    \toprule
    \multicolumn{5}{c}{\textbf{Synthetic and Real}} \\
    & \multicolumn{2}{c}{Synthetic} & \multicolumn{2}{c}{Real} \\
    \cmidrule(lr){2-3} \cmidrule(lr){4-5}
    Model & Full & Crop & Full & Crop \\ \midrule
    GPT-5 & 77.6\,{\scriptsize[72.9, 82.3]} & 86.9\,{\scriptsize[83.0, 90.4]} & 81.6\,{\scriptsize[73.0, 89.3]} & 79.9\,{\scriptsize[72.1, 87.3]} \\
    GPT-5.4 & 86.0\,{\scriptsize[82.0, 89.7]} & 88.1\,{\scriptsize[84.6, 91.6]} & 84.8\,{\scriptsize[77.9, 91.4]} & \textbf{88.5}\,{\scriptsize[81.6, 94.7]} \\
    Claude Sonnet 4 & 34.0\,{\scriptsize[28.9, 39.3]} & 65.1\,{\scriptsize[59.7, 70.3]} & 57.8\,{\scriptsize[47.1, 67.6]} & 61.5\,{\scriptsize[52.5, 70.5]} \\
    Claude Sonnet 5 & 80.7\,{\scriptsize[76.4, 84.9]} & 79.4\,{\scriptsize[74.6, 83.9]} & 77.0\,{\scriptsize[68.4, 85.2]} & 70.5\,{\scriptsize[61.5, 79.1]} \\
    Gemini 2.5 Pro & 80.9\,{\scriptsize[76.3, 85.0]} & 83.6\,{\scriptsize[79.3, 87.6]} & 79.1\,{\scriptsize[71.3, 86.5]} & 77.5\,{\scriptsize[69.3, 85.2]} \\
    Gemini 3.1 Pro & \textbf{87.7}\,{\scriptsize[84.1, 91.1]} & \textbf{89.6}\,{\scriptsize[86.0, 92.7]} & \textbf{89.3}\,{\scriptsize[83.2, 95.1]} & 88.1\,{\scriptsize[82.0, 93.4]} \\
    Qwen3-VL-32B & 50.3\,{\scriptsize[44.7, 56.0]} & 55.7\,{\scriptsize[49.7, 61.6]} & 41.8\,{\scriptsize[32.0, 51.6]} & 39.3\,{\scriptsize[30.3, 48.4]} \\ 
    \bottomrule
    \end{tabular}

    \vspace{0.8em}

    \begin{tabular}{llllll}
    \toprule
    \multicolumn{6}{c}{\textbf{Revision Category}} \\
    Model & Layout & Color & Text Read. & Usability & Learnability \\ \midrule
    GPT-5 & 76.6 {\scriptsize[66.4, 85.9]} & 84.3 {\scriptsize[77.1, 90.7]} & 91.0 {\scriptsize[83.3, 97.2]} & 81.9 {\scriptsize[72.9, 90.3]} & 90.3 {\scriptsize[84.7, 95.1]} \\
    GPT-5.4 & 75.8 {\scriptsize[66.4, 85.2]} & 87.1 {\scriptsize[77.1, 95.0]} & 90.3 {\scriptsize[81.9, 97.2]} & 77.8 {\scriptsize[66.7, 88.2]} & 81.2 {\scriptsize[70.8, 90.3]} \\
    Claude Sonnet 4 & 32.8 {\scriptsize[18.8, 46.9]} & 32.1 {\scriptsize[20.0, 45.0]} & 45.8 {\scriptsize[32.6, 59.7]} & 36.1 {\scriptsize[25.7, 47.2]} & 38.9 {\scriptsize[25.7, 52.1]} \\
    Claude Sonnet 5 & 71.9 {\scriptsize[58.6, 83.6]} & 87.9 {\scriptsize[80.0, 94.3]} & 93.8 {\scriptsize[88.2, 98.6]} & 81.9 {\scriptsize[72.2, 90.3]} & 82.6 {\scriptsize[73.6, 90.3]} \\
    Gemini 2.5 Pro & 79.7 {\scriptsize[69.5, 88.3]} & 81.4 {\scriptsize[72.9, 89.3]} & 88.2 {\scriptsize[81.2, 94.4]} & 74.3 {\scriptsize[64.6, 83.3]} & 78.5 {\scriptsize[69.4, 86.8]} \\
    Gemini 3.1 Pro & 76.6 {\scriptsize[64.8, 87.5]} & 94.3 {\scriptsize[88.6, 98.6]} & 97.2 {\scriptsize[93.8, 100.0]} & 88.2 {\scriptsize[80.6, 95.1]} & 87.5 {\scriptsize[78.5, 94.4]} \\
    Qwen3-VL-32B & 46.9 {\scriptsize[33.6, 60.9]} & 67.9 {\scriptsize[55.7, 79.3]} & 81.9 {\scriptsize[72.2, 91.0]} & 63.9 {\scriptsize[54.9, 72.9]} & 57.6 {\scriptsize[45.8, 68.8]} \\
    \bottomrule
    \end{tabular}

    \caption{Per-cell 3-judge-median scores and case-level cluster bootstrap 95\% confidence intervals ($B{=}10{,}000$) underlying Tables~\ref{tab:results_modality}, \ref{tab:results_css_framework}, \ref{tab:results_category}, \ref{tab:results_site_type}, and~\ref{tab:results_real}.}
    \label{tab:marginal_ci}
\end{table*}